\pdfoutput=1
\documentclass[11pt]{article}
\usepackage[preprint]{acl}
\usepackage{times}
\usepackage{latexsym}
\usepackage[T1]{fontenc}
\usepackage[utf8]{inputenc}
\usepackage{microtype}
\usepackage{inconsolata}
\usepackage{graphicx}
\usepackage{booktabs}
\usepackage{float}
\usepackage{array}
\usepackage{colortbl}
\usepackage{amsmath}
\usepackage[skins]{tcolorbox}
\usepackage{pgfplots}
\usepgfplotslibrary{statistics,groupplots}
\usetikzlibrary{calc}
\usepackage{annotate-equations}
\pgfplotsset{compat=1.17}

\definecolor{closedfill}{HTML}{C3B5DD}
\definecolor{closedline}{HTML}{6E5A9A}
\definecolor{openfill}{HTML}{E6A9B8}
\definecolor{openline}{HTML}{A34D68}
\definecolor{basefill}{HTML}{C9C7C4}
\definecolor{baseline}{HTML}{73706C}
\definecolor{headtint}{HTML}{F5F5F5}
\definecolor{framegrey}{HTML}{D4D4D4}
\definecolor{mapland}{HTML}{F5F5F5}
\definecolor{mapstudy}{HTML}{E5E5E5}
\definecolor{markink}{HTML}{171717}
\definecolor{takeawaybg}{HTML}{F4F1F8}
\definecolor{takeawayink}{HTML}{56447D}
\makeatletter\def\cantarell@scale{0.86}\makeatother
\newcommand{\figfont}{\fontfamily{cantarell-LF}\selectfont}
\newcommand{\figtick}{\figfont\fontsize{9.6}{11.2}\selectfont}
\newcommand{\figlabel}{\figfont\fontsize{10.8}{12.4}\selectfont}
\renewcommand{\eqnannotationfont}{\figfont\fontsize{8.0}{9.0}\selectfont}
\renewcommand{\eqnhighlightshade}{22}
\pgfplotsset{every axis/.append style={axis line style={line width=0.8pt}, tick style={line width=0.6pt, black!60}, xtick pos=bottom, ytick pos=left}}

\newtcolorbox{researchinsightbox}{
  enhanced,
  colback=takeawaybg,
  colframe=takeawaybg,
  boxrule=0pt,
  arc=2pt,
  left=6.5pt,
  right=6.5pt,
  top=4.2pt,
  bottom=4.2pt,
  fontupper=\normalsize,
  before skip=5.5pt,
  after skip=5.5pt
}
\newcommand{\researchtakeaway}[2]{%
  \begin{researchinsightbox}%
    \textcolor{takeawayink}{\textbf{Takeaway #1.}} #2%
  \end{researchinsightbox}%
}

\usepackage{enumitem}
\newenvironment{squishlistnum}{%
  \begin{enumerate}[leftmargin=*, itemsep=1pt, parsep=0pt, topsep=2pt, partopsep=0pt]}{%
  \end{enumerate}}

\definecolor{errbg}{HTML}{FAE9EE}
\newcommand{\misheard}[1]{{\setlength{\fboxsep}{0.65pt}\colorbox{errbg}{\rule[-1.4pt]{0pt}{6.9pt}\smash{\textcolor{openline}{\textbf{#1}}}}}}
\definecolor{gapa}{HTML}{FAE9EE}
\definecolor{gapb}{HTML}{F0C6D1}
\definecolor{gapc}{HTML}{DF95A8}
\newcommand{\gap}[2]{{\setlength{\fboxsep}{1pt}\colorbox{gap#1}{\rule[-1.9pt]{0pt}{8.6pt}\smash{#2}}}}
\newcommand{\flag}[1]{{\setlength{\fboxsep}{0pt}\setlength{\fboxrule}{0.2pt}\def\np{np}\def\thisflag{#1}\ifx\thisflag\np\makebox[15pt]{\includegraphics[height=11pt]{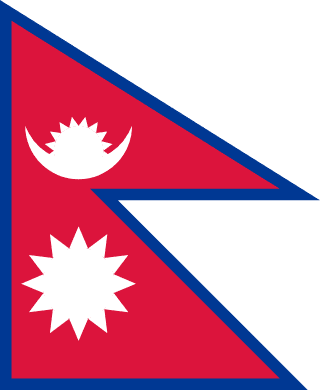}}\else\fcolorbox{framegrey}{white}{\includegraphics[width=15pt,height=9.8pt]{figures/flags/#1.png}}\fi}}
\newcommand{\heard}[5]{\makebox[18pt][l]{\raisebox{-3.6pt}{\flag{#3}}}\makebox[27pt][l]{\begin{tabular}{@{}l@{}}\textbf{#1}\\(#2)\end{tabular}}\begin{tabular}{@{}l@{}}#4\\#5\end{tabular}}

\title{Accent Bias in Automatic Speech Recognition for\\ South and Southeast Asian English Speakers}
\author{
  Hasini Jasthi\textsuperscript{1} \
  Chahat Raj\textsuperscript{2} \
  Anjishnu Mukherjee\textsuperscript{2} \
  Ziwei Zhu\textsuperscript{2} \\
  \textsuperscript{1}Thomas Jefferson High School for Science and Technology, \textsuperscript{2}George Mason University \\
  \texttt{2027hjasthi@tjhsst.edu} \: \texttt{\{craj,amukher6,zzhu20\}@gmu.edu}
}

\begin{document}
\maketitle

\begin{abstract}
Automatic speech recognition (ASR) works better for some speakers than for others, yet evaluations often pool non-native English speakers into one group or focus on a single accent. We investigate accent bias in English ASR across South and Southeast Asia. We evaluate and compare four systems, two open-source (Vosk and Meta) and two closed-source (Apple and Wispr), on 326 speakers reading the same passage, comprising 236 non-native speakers from seven countries spanning 24 first languages and 90 native speakers. We examine accuracy across countries, native varieties, speaker backgrounds, language resources, model scale, and post-processing, alongside transcript-level error mechanisms. Highest- and lowest-scoring countries differ by 7 to 21 percentage points, and even choosing each speaker's best system leaves 26\% to 38\% of Bangladeshi, Thai, and Cambodian speakers below 90\% accuracy. First-language text resources fail to predict which groups fare worst, whereas most excess misses are near-miss word substitutions on consonants absent from speakers' first languages. A single non-native average therefore conceals the speakers whom ASR serves worst, motivating disaggregated evaluation across speaker groups.\footnote{Code and data: \href{https://github.com/hjasthi203/accentbias}{\texttt{github.com/hjasthi203/accentbias}}.}
\end{abstract}

\section{Introduction}

\begin{figure}[t]
\centering
\begin{tikzpicture}
\node[draw=black, line width=0.8pt, rounded corners=1.6pt, inner xsep=2.6pt, inner ysep=3.2pt] {%
\figfont\fontsize{7.7}{8.9}\selectfont\setlength{\tabcolsep}{0pt}\renewcommand{\arraystretch}{1}%
\begin{tabular}{@{}l@{}}
\makebox[45pt][l]{\textbf{Reference}}\begin{tabular}{@{}l@{}}\textbf{Six spoons of fresh snow peas, five thick slabs of}\\\textbf{blue cheese, and maybe a snack for her brother Bob.}\end{tabular}\\[11pt]
\heard{English}{ENG}{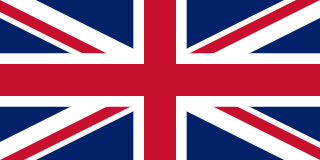}{six spoons of fresh snow peas five \misheard{think} slabs of}{blue cheese and maybe a snack for her brother bob}\\[7.2pt]
\heard{Punjabi}{PNB}{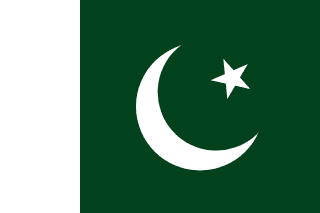}{six \misheard{point} of fresh snow peas five \misheard{take} slabs of}{blue cheese and maybe \misheard{yes} \misheard{and} for her brother bob}\\[7.2pt]
\heard{Tamil}{TAM}{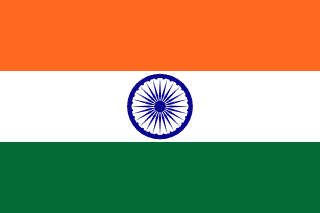}{six \misheard{bones} \misheard{or} fresh snow peas five \misheard{think} slabs of}{blue cheese and \misheard{may} \misheard{be} a snack for her brother bob}\\[7.2pt]
\heard{Sinhala}{SIN}{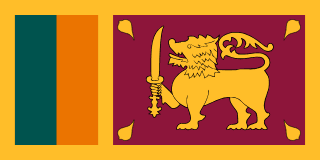}{six spoons of fresh snow peas five \misheard{six} slabs of}{blue cheese and \misheard{may} \misheard{be} a \misheard{snap} for \misheard{him} brother bob}\\[7.2pt]
\heard{Nepali}{NPI}{np}{six \misheard{forms} of \misheard{christ} snow peas five \misheard{take} slabs of blue}{cheese and \misheard{make} \misheard{it} \misheard{may} \misheard{be} a snack for her brother bob}\\[7.2pt]
\heard{Bengali}{BEN}{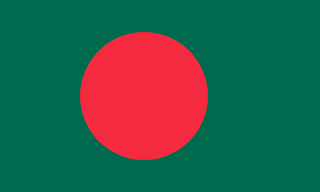}{six \misheard{blows} of fresh snow \misheard{is} \misheard{fight} \misheard{the} \misheard{slaps} \misheard{a}}{blue cheese and maybe \misheard{his} \misheard{neck} \misheard{of} her brother bob}\\[7.2pt]
\heard{Khmer}{KHM}{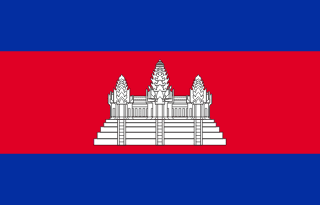}{six \misheard{born} \misheard{at} fresh snow \misheard{peer} five \misheard{feisty} \misheard{a} \misheard{slab} of}{blue cheese and maybe \misheard{it's} \misheard{not} for her \misheard{broader} bob}\\[7.2pt]
\heard{Thai}{THA}{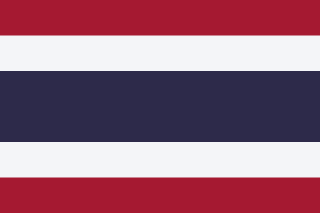}{six spoons \misheard{our} \misheard{fridge} \misheard{single} \misheard{piece} five \misheard{six} \misheard{wraps} \misheard{off}}{blue cheese and maybe \misheard{as} \misheard{knack} for her \misheard{bladder} bob}
\end{tabular}};
\end{tikzpicture}
\caption{Vosk transcripts from one median-half speaker per country (rose = misheard; ISO 639-3 codes). Misheard words rise steeply from English, Punjabi, and Tamil toward Bengali, Khmer, and Thai.}
\label{fig:teaser}
\end{figure}

Voice dictation, video captioning, and clinical documentation increasingly depend on automatic speech recognition (ASR). When a system mishears a speaker (Figure~\ref{fig:teaser}), users must repeat utterances, manually repair transcripts, or abandon voice interfaces. The stakes rise in healthcare workflows \citep{kumar2025}, where a plausible misheard word can silently alter a medical note. Prior work shows that these failures fall unevenly across groups, with substantially higher error rates for Black speakers \citep{koenecke2020} and specific varieties of English \citep{cambara2021}.

Current evaluations leave a central gap for multilingual regions like South and Southeast Asia. Single-accent benchmarks study Indian \citep{javed2023} or Nepali \citep{dahal2026} English in isolation, while macro-level studies of 171 countries link scores to US political alignment \citep{dichristofano2022}. Neither shows which speakers inside one region face the sharpest usability drop or whether switching products closes it. Archive studies link errors to first-language phonology and acquisition age, yet they examine only Otter \citep{chan2022,choe2022}. Evaluating multiple open- and closed-source systems on identical speech separates product quirks from shared regional and phonological gaps.

South and Southeast Asia is a sharp testbed because speakers under one regional label bring distinct sound systems and digital footprints to identical English words. Our sample spans six language families, including Indo-Aryan (Hindi), Dravidian (Tamil), Austroasiatic (Khmer), and Kra-Dai (Thai), across text-resource tiers \citep{joshi2020}. Country, first language, family, and acquisition history reflect distinct mechanisms; we analyze all four jointly around four questions:

\begin{itemize}[leftmargin=0pt, itemindent=0pt, label={}, labelsep=0pt, itemsep=4pt, parsep=0pt, topsep=4.5pt, partopsep=0pt]
\item \textbf{RQ1 (Regional and Native Disparities):} How widely does accuracy vary across countries and native varieties, and can switching systems give every speaker usable accuracy?
\item \textbf{RQ2 (Speaker Background):} Beyond country, which traits (starting age, age, residence, gender, and learning style) independently predict accuracy?
\item \textbf{RQ3 (Resources, Families, and Design):} Do text resources or language families explain regional gaps, and how do model scale and LLM post-processing reshape them?
\item \textbf{RQ4 (Error Mechanisms):} What error types drive the non-native gap, and do misheard words track first-language phonological transfer?
\end{itemize}

\noindent We make three contributions:
\begin{squishlistnum}
\item \textbf{Evaluate and compare diverse ASR systems} on 326 speakers reading one passage across two open-source and two closed-source engines.
\item \textbf{Disaggregate non-native and native variation} across seven countries, three native varieties, 24 first languages, six families, speaker traits, and whether choosing each speaker's strongest engine avoids low accuracy.
\item \textbf{Diagnose acoustic, phonological, and post-processing failures} via character-versus-word decomposition, substitution profiling, automatic list-reformatting analysis, and phonological transfer modeling.
\end{squishlistnum}

\section{Related Work}

We build on three lines of ASR fairness work covering speaker-group gaps, archive-based non-native speech, and South and Southeast Asian English.

\paragraph{Bias across Speaker Groups} Commercial ASR systems make roughly twice as many errors for Black speakers as for white speakers \citep{koenecke2020}, and accuracy varies widely across accents \citep{cambara2021}. Multilingual models such as Whisper likewise recognize native English better than non-native varieties \citep{graham2024}. Instead of testing one engine or a pooled average, we evaluate four open- and closed-source systems and measure who remains below usable accuracy even on their strongest engine.

\begin{table}[t]
\centering
\small
\setlength{\tabcolsep}{3.5pt}\setlength{\aboverulesep}{0pt}\setlength{\belowrulesep}{0pt}\setlength{\extrarowheight}{1.35pt}
\begin{tabular}{w{l}{33pt}w{l}{33pt}>{\raggedright\arraybackslash}p{131pt}}
\toprule
\textbf{System} & \textbf{Access} & \textbf{Configuration} \\
\midrule
Apple & Closed & Speech framework (en-US, default settings); macOS 26.6.1 \\[2pt]
Vosk & Open & Offline; small US English, v0.15 \\[2pt]
Meta & Open & Omnilingual ASR (1B CTC, v0.1.0) \\[2pt]
Wispr & Closed & Wispr Flow v1.6.1147; live desktop dictation \\
\bottomrule
\end{tabular}
\caption{ASR systems evaluated across 326 recordings, spanning offline, open-source, OS, and cloud engines.}
\label{tab:systems}
\end{table}

\begin{figure*}[!t]
\centering
\begin{tikzpicture}[font=\figfont]
\begin{groupplot}[
  group style={group size=4 by 1, horizontal sep=12pt, yticklabels at=edge left},
  width=0.275\textwidth, height=4.80cm, xmin=48, xmax=102, xtick={55,70,85,100},
  ytick={0,1,2,3,4,5,6,7,8,9}, yticklabels={USA (30),Australia (30),UK (30),Pakistan (31),India (124),Sri Lanka (12),Cambodia (8),Bangladesh (19),Nepal (19),Thailand (23)}, y dir=reverse, ymin=-0.65, ymax=9.65,
  ymajorgrids, grid style={gray!25}, tick label style={font=\figfont\fontsize{8.9}{10.0}\selectfont}, xticklabel={\pgfmathprintnumber[assume math mode=true]{\tick}},
  title style={yshift=-5pt, font=\figlabel\bfseries, align=center}, xlabel style={font=\figlabel}]

\nextgroupplot[title={\strut Apple}]
\draw[dashed, baseline, line width=0.8pt] (axis cs:96.6,-0.65) -- (axis cs:96.6,9.65);
\draw[densely dotted, black!50, line width=0.65pt] (axis cs:48,2.5) -- (axis cs:102,2.5);
\draw[basefill, line width=4.3pt] (axis cs:96.86,0) -- (axis cs:98.70,0);
\draw[basefill, line width=4.3pt] (axis cs:96.23,1) -- (axis cs:98.60,1);
\draw[basefill, line width=4.3pt] (axis cs:92.51,2) -- (axis cs:96.23,2);
\draw[closedfill, line width=4.3pt] (axis cs:93.45,3) -- (axis cs:96.31,3);
\draw[closedfill, line width=4.3pt] (axis cs:92.89,4) -- (axis cs:95.00,4);
\draw[closedfill, line width=4.3pt] (axis cs:84.30,5) -- (axis cs:96.86,5);
\draw[closedfill, line width=4.3pt] (axis cs:80.97,6) -- (axis cs:90.94,6);
\draw[closedfill, line width=4.3pt] (axis cs:83.75,7) -- (axis cs:94.05,7);
\draw[closedfill, line width=4.3pt] (axis cs:82.30,8) -- (axis cs:92.07,8);
\draw[closedfill, line width=4.3pt] (axis cs:81.03,9) -- (axis cs:87.84,9);
\addplot[only marks, mark=*, mark size=1.95pt, mark options={draw=baseline, fill=baseline}] coordinates {(97.8,0) (97.5,1) (94.5,2)};
\addplot[only marks, mark=*, mark size=1.95pt, mark options={draw=closedline, fill=closedline}] coordinates {(95.0,3) (94.0,4) (91.9,5) (86.0,6) (89.3,7) (87.6,8) (84.4,9)};

\nextgroupplot[title={\strut Vosk}]
\draw[dashed, baseline, line width=0.8pt] (axis cs:83.4,-0.65) -- (axis cs:83.4,9.65);
\draw[densely dotted, black!50, line width=0.65pt] (axis cs:48,2.5) -- (axis cs:102,2.5);
\draw[basefill, line width=4.3pt] (axis cs:81.59,0) -- (axis cs:88.17,0);
\draw[basefill, line width=4.3pt] (axis cs:82.41,1) -- (axis cs:88.31,1);
\draw[basefill, line width=4.3pt] (axis cs:75.36,2) -- (axis cs:83.58,2);
\draw[openfill, line width=4.3pt] (axis cs:73.91,3) -- (axis cs:82.19,3);
\draw[openfill, line width=4.3pt] (axis cs:73.70,4) -- (axis cs:77.90,4);
\draw[openfill, line width=4.3pt] (axis cs:64.61,5) -- (axis cs:85.51,5);
\draw[openfill, line width=4.3pt] (axis cs:56.70,6) -- (axis cs:79.35,6);
\draw[openfill, line width=4.3pt] (axis cs:52.63,7) -- (axis cs:71.40,7);
\draw[openfill, line width=4.3pt] (axis cs:54.84,8) -- (axis cs:74.90,8);
\draw[openfill, line width=4.3pt] (axis cs:50.72,9) -- (axis cs:63.83,9);
\addplot[only marks, mark=*, mark size=1.95pt, mark options={draw=baseline, fill=baseline}] coordinates {(84.9,0) (85.5,1) (79.9,2)};
\addplot[only marks, mark=*, mark size=1.95pt, mark options={draw=openline, fill=openline}] coordinates {(78.2,3) (75.8,4) (77.2,5) (67.9,6) (62.3,7) (65.4,8) (57.3,9)};

\nextgroupplot[title={\strut Meta}]
\draw[dashed, baseline, line width=0.8pt] (axis cs:92.9,-0.65) -- (axis cs:92.9,9.65);
\draw[densely dotted, black!50, line width=0.65pt] (axis cs:48,2.5) -- (axis cs:102,2.5);
\draw[basefill, line width=4.3pt] (axis cs:92.95,0) -- (axis cs:95.31,0);
\draw[basefill, line width=4.3pt] (axis cs:91.55,1) -- (axis cs:94.25,1);
\draw[basefill, line width=4.3pt] (axis cs:89.32,2) -- (axis cs:93.29,2);
\draw[openfill, line width=4.3pt] (axis cs:88.97,3) -- (axis cs:93.22,3);
\draw[openfill, line width=4.3pt] (axis cs:89.26,4) -- (axis cs:91.58,4);
\draw[openfill, line width=4.3pt] (axis cs:79.35,5) -- (axis cs:93.12,5);
\draw[openfill, line width=4.3pt] (axis cs:76.81,6) -- (axis cs:87.50,6);
\draw[openfill, line width=4.3pt] (axis cs:72.01,7) -- (axis cs:87.64,7);
\draw[openfill, line width=4.3pt] (axis cs:61.17,8) -- (axis cs:86.35,8);
\draw[openfill, line width=4.3pt] (axis cs:71.08,9) -- (axis cs:77.95,9);
\addplot[only marks, mark=*, mark size=1.95pt, mark options={draw=baseline, fill=baseline}] coordinates {(94.2,0) (92.9,1) (91.4,2)};
\addplot[only marks, mark=*, mark size=1.95pt, mark options={draw=openline, fill=openline}] coordinates {(91.1,3) (90.5,4) (88.0,5) (81.9,6) (80.8,7) (75.0,8) (74.5,9)};

\nextgroupplot[title={\strut Wispr}]
\draw[dashed, baseline, line width=0.8pt] (axis cs:98.7,-0.65) -- (axis cs:98.7,9.65);
\draw[densely dotted, black!50, line width=0.65pt] (axis cs:48,2.5) -- (axis cs:102,2.5);
\draw[basefill, line width=4.3pt] (axis cs:98.60,0) -- (axis cs:99.57,0);
\draw[basefill, line width=4.3pt] (axis cs:98.70,1) -- (axis cs:99.66,1);
\draw[basefill, line width=4.3pt] (axis cs:96.62,2) -- (axis cs:98.79,2);
\draw[closedfill, line width=4.3pt] (axis cs:98.04,3) -- (axis cs:99.30,3);
\draw[closedfill, line width=4.3pt] (axis cs:97.38,4) -- (axis cs:98.63,4);
\draw[closedfill, line width=4.3pt] (axis cs:91.43,5) -- (axis cs:99.15,5);
\draw[closedfill, line width=4.3pt] (axis cs:87.14,6) -- (axis cs:95.83,6);
\draw[closedfill, line width=4.3pt] (axis cs:89.47,7) -- (axis cs:96.19,7);
\draw[closedfill, line width=4.3pt] (axis cs:88.33,8) -- (axis cs:97.87,8);
\draw[closedfill, line width=4.3pt] (axis cs:91.37,9) -- (axis cs:95.91,9);
\addplot[only marks, mark=*, mark size=1.95pt, mark options={draw=baseline, fill=baseline}] coordinates {(99.1,0) (99.2,1) (97.8,2)};
\addplot[only marks, mark=*, mark size=1.95pt, mark options={draw=closedline, fill=closedline}] coordinates {(98.7,3) (98.1,4) (96.3,5) (91.7,6) (93.1,7) (94.1,8) (93.7,9)};
\end{groupplot}
\node[font=\figlabel] at ($(group c1r1.south)!0.5!(group c4r1.south)-(0,0.70cm)$) {Mean word accuracy (\%, higher is better)};
\end{tikzpicture}
\caption{Mean word accuracy across all three native English varieties (grey, above dotted line) and all seven South and Southeast Asian countries (bars = 95\% bootstrap intervals; dashed line = pooled native mean). \textbf{Takeaway:} US and Australian speakers match across systems, UK speakers sit alongside Pakistani and Indian speakers, and accuracy drops steeply toward Cambodia, Bangladesh, Nepal, and Thailand.}
\label{fig:native_var}
\end{figure*}
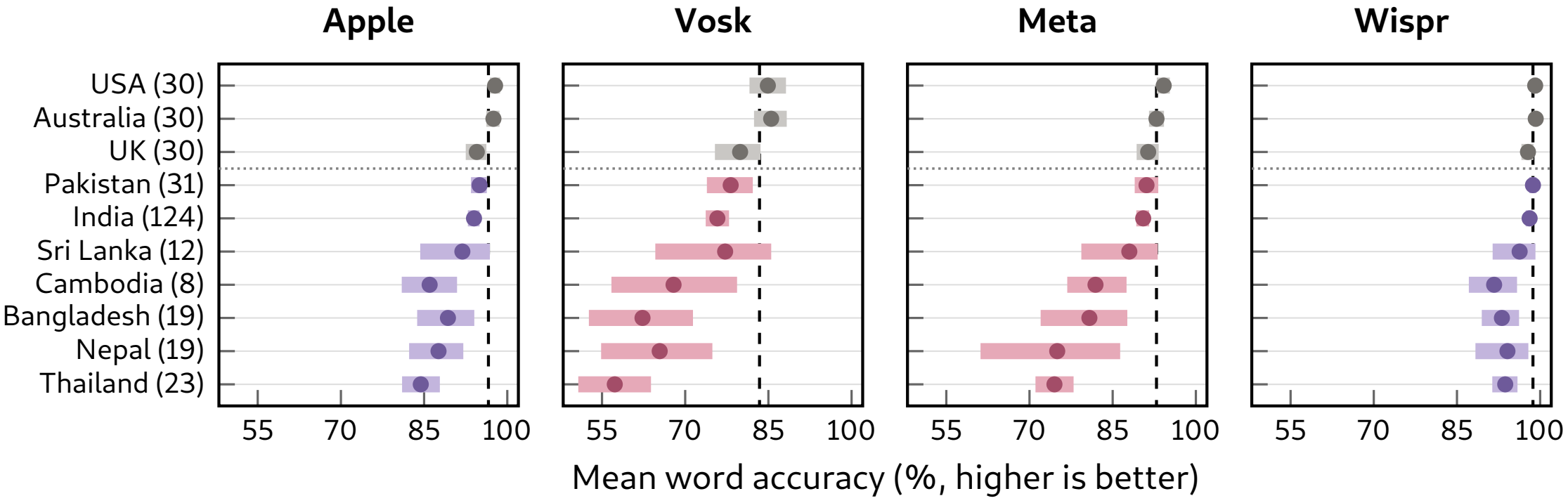

\paragraph{Non-native English in Speech Archives} Three studies analyze the GMU Speech Accent Archive. \citet{dichristofano2022} evaluate 171 countries and link scores to US political alignment. \citet{chan2022} evaluate Otter across 24 varieties, finding lower scores for tonal first languages and later starters, while \citet{choe2022} link Otter's consonant-cluster misses to first-language phonotactics. We examine whether these rankings, trait effects, and consonant transfer hold across four engines, whether text resources \citep{joshi2020} predict accented English risk, and how LLM post-processing reshapes gaps.

\paragraph{South and Southeast Asian English} Targeted benchmarks examine Indian English \citep{javed2023}, Nepali English \citep{dahal2026}, Indian clinical speech \citep{kumar2025}, and low-resource South Asian languages \citep{azeemi2026}. Each examines one country or closely related languages, whereas we benchmark seven neighboring countries on identical speech, adding Khmer, Nepali, and Sinhala alongside Indian, Pakistani, Bangladeshi, and Thai speakers.

\section{Methods}

We build a fixed-passage corpus (\S\ref{sec:data}), run four ASR systems (\S\ref{sec:systems}, Table~\ref{tab:systems}), and evaluate word, character, usability, and sound errors (\S\ref{sec:scoring}).

\subsection{Data}
\label{sec:data}

We draw recordings from the George Mason University (GMU) Speech Accent Archive \citep{archive}, where every speaker reads the same 69-word English passage (``Please call Stella''). Holding the script constant removes vocabulary and grammar confounds, isolating pronunciation and recording effects. Our sample covers 236 non-native speakers from seven countries: Bangladesh, Cambodia, India, Nepal, Pakistan, Sri Lanka, and Thailand.\footnote{We exclude six speakers born in these countries: one home-sign speaker, one native French speaker raised in France from age 4, and four speakers who list English as native.} Their 24 first languages include under-resourced ones such as Khmer, Sylheti, Newar, and Pahari. As a native baseline, we take the first 30 native speakers by archive ID from the US, the UK, and Australia (90 total). Archive metadata record age, gender, starting age for English, English-speaking residence, and learning style (academic versus naturalistic).

\subsection{Systems}
\label{sec:systems}

We evaluate four systems spanning distinct deployment regimes (Table~\ref{tab:systems}), complementing studies centered on Whisper \citep{graham2024} or Otter \citep{chan2022}. Vosk \citep{vosk} is a lightweight offline open-source recognizer, and Meta's Omnilingual ASR \citep{omnilingual} is a large open-source multilingual acoustic model using connectionist temporal classification (CTC). On the closed side, Apple \citep{apple_speech} offers built-in OS dictation, while Wispr Flow \citep{wispr_flow} pairs cloud recognition with LLM post-processing, separating small-model limits, acoustic decoding, and rewriting.

Vosk, Apple, and Meta transcribed 16\,kHz mono audio directly, splitting clips over 30\,s at quiet pauses for Meta's 40\,s window. Wispr transcribes via live desktop dictation; each recording was played once into the application in real time. To test whether model scale within one architecture narrows accent gaps, we also compare Meta's 300-million-parameter and 1-billion-parameter Omnilingual ASR models across all 326 clips.

\begin{table}[t]
\centering
\small
\setlength{\tabcolsep}{2pt}\setlength{\aboverulesep}{0pt}\setlength{\belowrulesep}{0pt}\setlength{\extrarowheight}{1.3pt}
\begin{tabular}{w{l}{31pt}w{r}{21pt}w{r}{35pt}w{r}{25pt}w{r}{35pt}w{r}{18pt}w{r}{25.5pt}}
\toprule
 & \multicolumn{2}{c}{\textbf{Mean (\%)}} & \multicolumn{2}{c}{\textbf{Median (\%)}} & \textbf{Gap} & \textbf{Effect} \\
\textbf{System} & Nat. & Non-nat. & Nat. & Non-nat. & (pts) & size \\
\midrule
Apple & 96.6 & 91.9 & 98.6 & 94.2 & 4.3 & .45 \\
Vosk & 83.4 & 72.2 & 85.5 & 75.4 & 10.1 & .46 \\
Meta & 92.9 & 86.6 & 94.2 & 89.9 & 4.3 & .38 \\
Wispr & 98.7 & 96.7 & 100.0 & 98.6 & 1.4 & .22 \\
\bottomrule
\end{tabular}
\caption{Native versus non-native word accuracy on all four systems (corrected $p < .0001$; Wispr $p = .005$; gap = median difference; effect = rank-biserial).}
\label{tab:native}
\end{table}

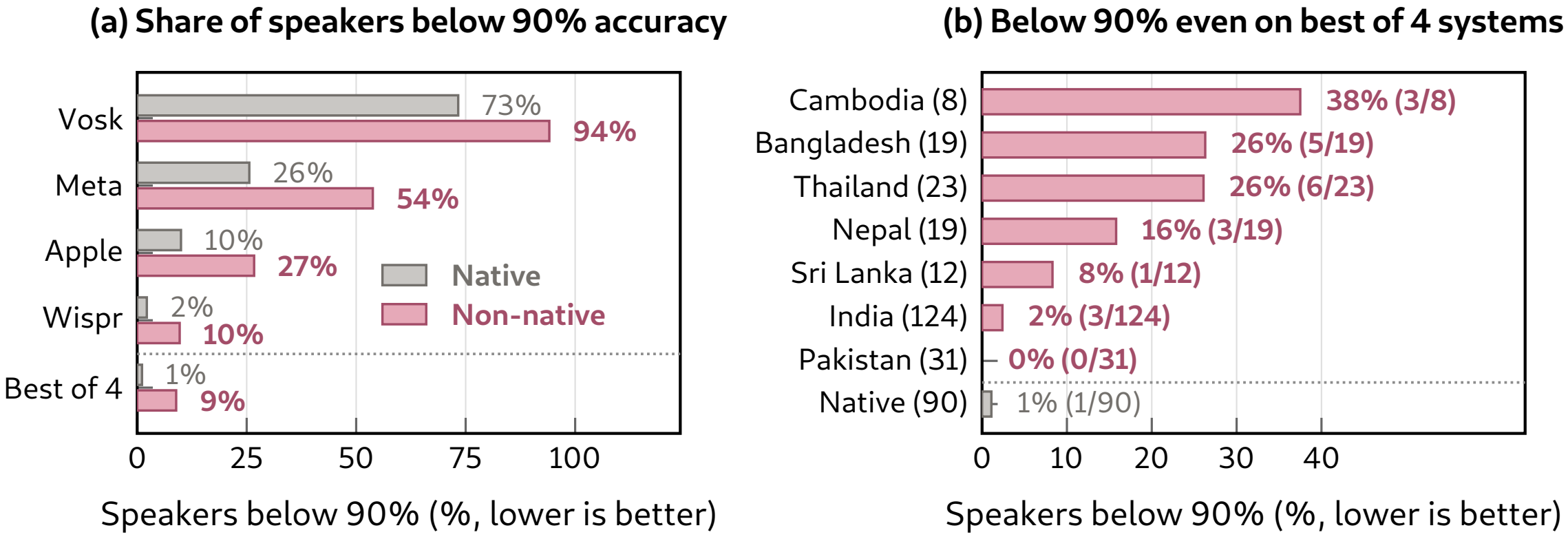
\begin{figure*}[!t]
\centering
\begin{tikzpicture}[font=\figfont]
\begin{groupplot}[
  group style={group size=2 by 1, horizontal sep=2.90cm},
  height=5.05cm, y dir=reverse,
  xmajorgrids, grid style={gray!25}, tick label style={font=\figtick},
  xticklabel={\pgfmathprintnumber[assume math mode=true]{\tick}},
  title style={yshift=-1pt, font=\figlabel\bfseries, align=center},
  xlabel style={font=\figlabel, yshift=-1pt}]

\nextgroupplot[
  title={(a) Share of speakers below 90\% accuracy},
  width=0.425\textwidth, xmin=0, xmax=124, xtick={0,25,50,75,100},
  ytick={0,1,2,3,4}, yticklabels={Vosk,Meta,Apple,Wispr,Best of 4}, yticklabel style={align=right},
  ymin=-0.68, ymax=4.68, xlabel={Speakers below 90\% (\%, lower is better)}]
\draw[densely dotted, black!45, line width=0.7pt] (axis cs:0,3.5) -- (axis cs:124,3.5);
\fill[fill=basefill, draw=baseline, line width=0.65pt] (axis cs:0,-0.34) rectangle (axis cs:73.3,-0.04);
\fill[fill=basefill, draw=baseline, line width=0.65pt] (axis cs:0,0.66) rectangle (axis cs:25.6,0.96);
\fill[fill=basefill, draw=baseline, line width=0.65pt] (axis cs:0,1.66) rectangle (axis cs:10.0,1.96);
\fill[fill=basefill, draw=baseline, line width=0.65pt] (axis cs:0,2.66) rectangle (axis cs:2.2,2.96);
\fill[fill=basefill, draw=baseline, line width=0.65pt] (axis cs:0,3.66) rectangle (axis cs:1.1,3.96);
\fill[fill=openfill, draw=openline, line width=0.65pt] (axis cs:0,0.04) rectangle (axis cs:94.1,0.34);
\fill[fill=openfill, draw=openline, line width=0.65pt] (axis cs:0,1.04) rectangle (axis cs:53.8,1.34);
\fill[fill=openfill, draw=openline, line width=0.65pt] (axis cs:0,2.04) rectangle (axis cs:26.7,2.34);
\fill[fill=openfill, draw=openline, line width=0.65pt] (axis cs:0,3.04) rectangle (axis cs:9.7,3.34);
\fill[fill=openfill, draw=openline, line width=0.65pt] (axis cs:0,4.04) rectangle (axis cs:8.9,4.34);
\node[font=\figfont\fontsize{9.2}{10.2}\selectfont, anchor=west, text=baseline] at (axis cs:75.5,-0.19) {73\%};
\node[font=\figfont\fontsize{9.2}{10.2}\selectfont\bfseries, anchor=west, text=openline] at (axis cs:96.3,0.19) {94\%};
\node[font=\figfont\fontsize{9.2}{10.2}\selectfont, anchor=west, text=baseline] at (axis cs:27.8,0.81) {26\%};
\node[font=\figfont\fontsize{9.2}{10.2}\selectfont\bfseries, anchor=west, text=openline] at (axis cs:56.0,1.19) {54\%};
\node[font=\figfont\fontsize{9.2}{10.2}\selectfont, anchor=west, text=baseline] at (axis cs:12.2,1.81) {10\%};
\node[font=\figfont\fontsize{9.2}{10.2}\selectfont\bfseries, anchor=west, text=openline] at (axis cs:28.9,2.19) {27\%};
\node[font=\figfont\fontsize{9.2}{10.2}\selectfont, anchor=west, text=baseline] at (axis cs:4.4,2.80) {2\%};
\node[font=\figfont\fontsize{9.2}{10.2}\selectfont\bfseries, anchor=west, text=openline] at (axis cs:11.9,3.20) {10\%};
\node[font=\figfont\fontsize{9.2}{10.2}\selectfont, anchor=west, text=baseline] at (axis cs:3.3,3.80) {1\%};
\node[font=\figfont\fontsize{9.2}{10.2}\selectfont\bfseries, anchor=west, text=openline] at (axis cs:11.1,4.20) {9\%};
\fill[fill=basefill, draw=baseline, line width=0.65pt] (axis cs:56,2.18) rectangle (axis cs:66,2.48);
\node[font=\figtick\bfseries, anchor=west, text=baseline] at (axis cs:68.5,2.33) {Native};
\fill[fill=openfill, draw=openline, line width=0.65pt] (axis cs:56,2.76) rectangle (axis cs:66,3.06);
\node[font=\figtick\bfseries, anchor=west, text=openline] at (axis cs:68.5,2.91) {Non-native};

\nextgroupplot[
  title={(b) Below 90\% even on best of 4 systems},
  width=0.425\textwidth, xmin=0, xmax=64, xtick={0,10,20,30,40},
  ytick={0,1,2,3,4,5,6,7}, yticklabels={Cambodia (8),Bangladesh (19),Thailand (23),Nepal (19),Sri Lanka (12),India (124),Pakistan (31),Native (90)},
  ymin=-0.68, ymax=7.68, xlabel={Speakers below 90\% (\%, lower is better)}]
\draw[densely dotted, black!45, line width=0.7pt] (axis cs:0,6.5) -- (axis cs:64,6.5);
\fill[fill=openfill, draw=openline, line width=0.65pt] (axis cs:0,-0.29) rectangle (axis cs:37.5,0.29);
\fill[fill=openfill, draw=openline, line width=0.65pt] (axis cs:0,0.71) rectangle (axis cs:26.3,1.29);
\fill[fill=openfill, draw=openline, line width=0.65pt] (axis cs:0,1.71) rectangle (axis cs:26.1,2.29);
\fill[fill=openfill, draw=openline, line width=0.65pt] (axis cs:0,2.71) rectangle (axis cs:15.8,3.29);
\fill[fill=openfill, draw=openline, line width=0.65pt] (axis cs:0,3.71) rectangle (axis cs:8.3,4.29);
\fill[fill=openfill, draw=openline, line width=0.65pt] (axis cs:0,4.71) rectangle (axis cs:2.4,5.29);
\fill[fill=basefill, draw=baseline, line width=0.65pt] (axis cs:0,6.71) rectangle (axis cs:1.1,7.29);
\node[font=\figfont\fontsize{9.2}{10.2}\selectfont\bfseries, anchor=west, text=openline] at (axis cs:38.9,0) {38\% (3/8)};
\node[font=\figfont\fontsize{9.2}{10.2}\selectfont\bfseries, anchor=west, text=openline] at (axis cs:27.7,1) {26\% (5/19)};
\node[font=\figfont\fontsize{9.2}{10.2}\selectfont\bfseries, anchor=west, text=openline] at (axis cs:27.5,2) {26\% (6/23)};
\node[font=\figfont\fontsize{9.2}{10.2}\selectfont\bfseries, anchor=west, text=openline] at (axis cs:17.2,3) {16\% (3/19)};
\node[font=\figfont\fontsize{9.2}{10.2}\selectfont\bfseries, anchor=west, text=openline] at (axis cs:9.7,4) {8\% (1/12)};
\node[font=\figfont\fontsize{9.2}{10.2}\selectfont\bfseries, anchor=west, text=openline] at (axis cs:3.8,5) {2\% (3/124)};
\node[font=\figfont\fontsize{9.2}{10.2}\selectfont\bfseries, anchor=west, text=openline] at (axis cs:1.4,6) {0\% (0/31)};
\node[font=\figfont\fontsize{9.2}{10.2}\selectfont, anchor=west, text=baseline] at (axis cs:2.5,7) {1\% (1/90)};
\end{groupplot}
\end{tikzpicture}
\caption{Share of speakers below 90\% accuracy on each system and on each speaker's best of the four systems (a), and country rates for speakers' best-system scores (b). \textbf{Takeaway:} Even choosing each speaker's strongest engine leaves 26\% to 38\% of Bangladeshi, Thai, and Cambodian speakers below 90\%.}
\label{fig:bestof4}
\end{figure*}

\subsection{Evaluation}
\label{sec:scoring}

We score transcripts with jiwer v4.0.0 \citep{jiwer} after lowercasing, spelling single digits as words, and replacing punctuation and line breaks with spaces while keeping apostrophes. Standard word error rate (WER) counts three edits relative to the reference passage:
\vspace{11pt}
\begin{equation}
\mathrm{WER} = \frac{\eqnmarkbox[openline]{sub}{S} + \eqnmarkbox[closedline]{del}{D} + \eqnmarkbox[baseline]{ins}{I}}{\eqnmarkbox[baseline]{refn}{N}}.
\end{equation}
\annotate[yshift=0.45em]{above,left}{sub}{substitutions}
\annotate[yshift=1.35em]{above,right}{del}{deletions}
\annotate[yshift=0.45em]{above,right}{ins}{insertions}
\annotate[yshift=-0.45em]{below,right}{refn}{reference words ($N{=}69$)}
\vspace{5pt}

\noindent Here $S$ counts replaced words (``slabs'' as ``labs''), $D$ omitted words, $I$ inserted words, and $N = 69$. Word accuracy is $100 \times (1 - \mathrm{WER})$ on a 0\% to 100\% scale, where 100\% denotes an error-free transcript and heavily garbled outputs whose insertions push WER above 1 are floored at 0\%. On a 69-word passage, each extra error lowers accuracy by roughly 1.4 points, meaning a 10-point drop equals about seven extra words to repair.

Word accuracy alone treats a one-letter slip like a missing phrase; we therefore pair it with character accuracy, $100 \times (1 - \mathrm{CER})$, and separate counts of substitutions, deletions, and insertions. To measure practical usability, we track the share of speakers below 90\% word accuracy (about seven errors in a short paragraph) on each system and on each speaker's highest-scoring engine among the four. Word-level analysis marks a word missed when substituted or deleted.

Since accuracy distributions are left-skewed, we use non-parametric tests (Mann-Whitney U, Fisher's, and Kruskal-Wallis) with rank-biserial effect sizes (0 = no shift, 1 = full separation), and fit speaker-clustered generalized estimating equations (GEE) when pooling repeated clips per speaker across systems. Phonological odds ratios (Appendix~\ref{app:details}) come from a joint logistic GEE over six sound categories controlling for word type and system (values above 1 indicate extra error risk beyond the overall gap; five pairs missed by $\geq 50\%$ of native speakers excluded). Multiple-comparison corrections apply except in pooled GEE models and where noted. Under \citet{joshi2020}, classes 0--2 are low-resource and 3--5 high-resource.

\section{Results}

We report native gaps, regional variation, speaker traits, resources, scaling, and error patterns.

\subsection{Native and Non-native Speakers}
\label{sec:native}

\paragraph{Native speakers are recognized more accurately on every system} (Table~\ref{tab:native}). Every recognizer handles native speech better than South and Southeast Asian speech, though the editing burden varies sharply by design, from roughly one extra misheard word per passage on Wispr to about seven on Vosk. Open-source Meta matches commercial Apple's gap, showing that Vosk's steep drop stems from lightweight acoustic modeling rather than open licensing. The gap is not an artifact of US baselines or India's sample share, persisting against UK and Australian speakers alone and widening when countries are weighted equally (Appendix~\ref{app:country}).

\begin{figure}[t]
\centering
\begin{tikzpicture}[font=\figfont]
\begin{axis}[width=0.98\columnwidth, axis equal image, xmin=63, xmax=116, ymin=3.5, ymax=40.5,
  axis on top, xtick={65,75,85,95,105,115}, xticklabels={65\textdegree{}E,75\textdegree{}E,85\textdegree{}E,95\textdegree{}E,105\textdegree{}E,115\textdegree{}E},
  ytick={5,15,25,35}, yticklabels={5\textdegree{}N,15\textdegree{}N,25\textdegree{}N,35\textdegree{}N}, tick label style={font=\figfont\fontsize{8.5}{9.5}\selectfont},
  colormap={accmap}{rgb255=(142,63,92) rgb255=(214,136,158) rgb255=(192,172,212) rgb255=(216,204,234)},
  point meta min=72, point meta max=92,
  colorbar horizontal, colorbar style={xticklabel={\pgfmathprintnumber[assume math mode=true]{\tick}}, xlabel={Mean accuracy over 4 systems (\%)}, xlabel style={font=\figfont\fontsize{9.6}{11}\selectfont, yshift=3pt}, xticklabel style={font=\figfont\fontsize{8.5}{9.5}\selectfont}, height=0.16cm, at={(0,-0.16)}, anchor=north west}]
\fill[mapland] (axis cs:63,38.8) rectangle (axis cs:116,40.5);
\input{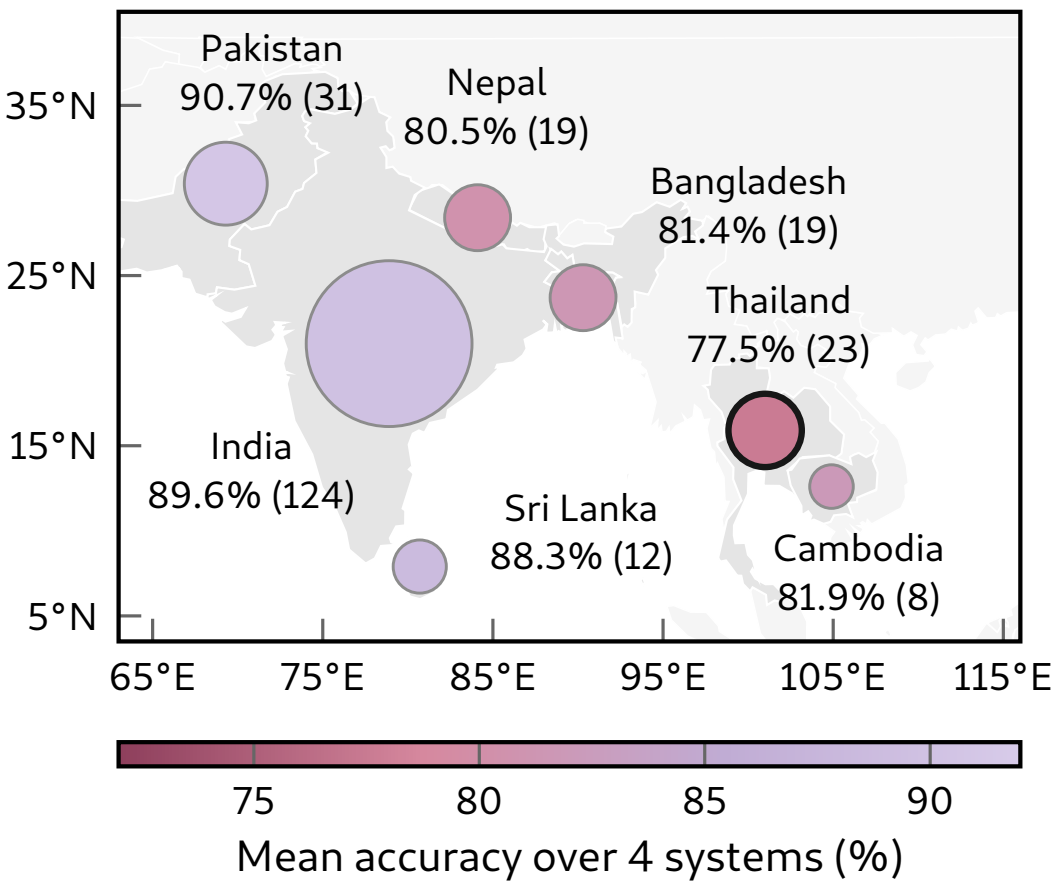}
\addplot[only marks, scatter, scatter src=explicit, mark=*, mark size=7.8pt, line width=0.55pt, scatter/use mapped color={draw=black!45, fill=mapped color}] coordinates {(69.3,30.4) [90.74]};
\addplot[only marks, scatter, scatter src=explicit, mark=*, mark size=15.6pt, line width=0.55pt, scatter/use mapped color={draw=black!45, fill=mapped color}] coordinates {(78.9,21.0) [89.60]};
\addplot[only marks, scatter, scatter src=explicit, mark=*, mark size=5.0pt, line width=0.55pt, scatter/use mapped color={draw=black!45, fill=mapped color}] coordinates {(80.7,7.9) [88.35]};
\addplot[only marks, scatter, scatter src=explicit, mark=*, mark size=6.2pt, line width=0.55pt, scatter/use mapped color={draw=black!45, fill=mapped color}] coordinates {(90.3,23.7) [81.39]};
\addplot[only marks, scatter, scatter src=explicit, mark=*, mark size=6.2pt, line width=0.55pt, scatter/use mapped color={draw=black!45, fill=mapped color}] coordinates {(84.1,28.4) [80.53]};
\addplot[only marks, scatter, scatter src=explicit, mark=*, mark size=6.9pt, very thick, scatter/use mapped color={draw=markink, fill=mapped color}] coordinates {(101.0,15.9) [77.50]};
\addplot[only marks, scatter, scatter src=explicit, mark=*, mark size=4.1pt, line width=0.55pt, scatter/use mapped color={draw=black!45, fill=mapped color}] coordinates {(104.9,12.6) [81.88]};
\node[font=\figfont\fontsize{8.3}{9.2}\selectfont, align=center, anchor=center, text=black] at (axis cs:72.0,36.8) {Pakistan\\90.7\% (31)};
\node[font=\figfont\fontsize{8.3}{9.2}\selectfont, align=center, anchor=center, text=black] at (axis cs:70.8,13.4) {India\\89.6\% (124)};
\node[font=\figfont\fontsize{8.3}{9.2}\selectfont, align=center, anchor=west, text=black] at (axis cs:83.6,9.8) {Sri Lanka\\88.3\% (12)};
\node[font=\figfont\fontsize{8.3}{9.2}\selectfont, align=center, anchor=west, text=black] at (axis cs:93.0,29.0) {Bangladesh\\81.4\% (19)};
\node[font=\figfont\fontsize{8.3}{9.2}\selectfont, align=center, anchor=center, text=black] at (axis cs:85.2,34.8) {Nepal\\80.5\% (19)};
\node[font=\figfont\fontsize{8.3}{9.2}\selectfont, align=center, anchor=center, text=black] at (axis cs:101.8,22.0) {Thailand\\77.5\% (23)};
\node[font=\figfont\fontsize{8.3}{9.2}\selectfont, align=center, anchor=center, text=black] at (axis cs:106.5,7.4) {Cambodia\\81.9\% (8)};
\end{axis}
\end{tikzpicture}
\caption{Regional mean accuracy across four engines (dot size = $n$). \textbf{Takeaway:} Accuracy drops eastward to Thailand (outlined) despite Thai's high written-text tier.}
\label{fig:map}
\end{figure}

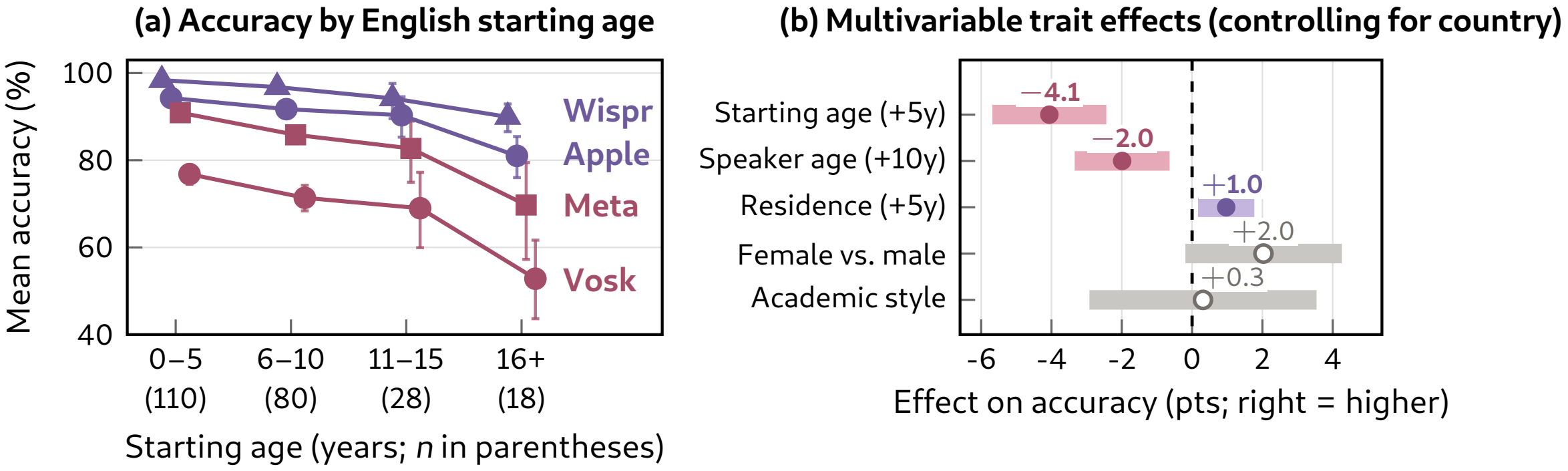
\begin{figure*}[!t]
\centering
\begin{tikzpicture}[font=\figfont]
\newcommand{\cibar}[4]{%
  \draw[#1, line width=0.85pt, opacity=0.78] (axis cs:#2,#3) -- (axis cs:#2,#4);
  \draw[#1, line width=0.85pt, opacity=0.78] (axis cs:#2-0.034,#3) -- (axis cs:#2+0.034,#3);
  \draw[#1, line width=0.85pt, opacity=0.78] (axis cs:#2-0.034,#4) -- (axis cs:#2+0.034,#4);
}
\begin{groupplot}[
  group style={group size=2 by 1, horizontal sep=2.95cm},
  height=4.30cm, tick label style={font=\figtick},
  title style={yshift=-4pt, font=\figlabel\bfseries, align=center},
  xlabel style={font=\figlabel, yshift=2pt}, ylabel style={font=\figlabel}]

\nextgroupplot[
  title={(a) Accuracy by English starting age},
  width=0.43\textwidth, xmin=-0.42, xmax=4.22, ymin=40, ymax=103,
  xtick={0,1,2,3}, xticklabels={0--5\\(110),6--10\\(80),11--15\\(28),16+\\(18)}, xticklabel style={align=center},
  ytick={40,60,80,100}, yticklabel={\pgfmathprintnumber[assume math mode=true]{\tick}},
  ymajorgrids, grid style={gray!25},
  xlabel={Starting age (years; \textit{n} in parentheses)}, ylabel={Mean accuracy (\%)}]
\cibar{closedline}{-0.12}{97.85}{98.83}
\cibar{closedline}{0.88}{95.69}{97.72}
\cibar{closedline}{1.88}{89.54}{97.62}
\cibar{closedline}{2.88}{86.55}{92.91}
\cibar{closedline}{-0.04}{93.21}{95.24}
\cibar{closedline}{0.96}{90.07}{93.24}
\cibar{closedline}{1.96}{85.30}{94.57}
\cibar{closedline}{2.96}{76.01}{85.43}
\cibar{openline}{0.04}{89.24}{92.17}
\cibar{openline}{1.04}{83.84}{87.74}
\cibar{openline}{2.04}{74.95}{88.98}
\cibar{openline}{3.04}{57.25}{79.47}
\cibar{openline}{0.12}{74.48}{78.95}
\cibar{openline}{1.12}{68.39}{74.26}
\cibar{openline}{2.12}{59.94}{77.23}
\cibar{openline}{3.12}{43.64}{61.67}
\addplot[closedline, line width=1.15pt, mark=triangle*, mark size=3.3pt, mark options={draw=closedline, fill=closedline}] coordinates {(-0.12,98.37) (0.88,96.78) (1.88,94.20) (2.88,89.94)};
\addplot[closedline, line width=1.15pt, mark=*, mark size=2.6pt, mark options={draw=closedline, fill=closedline}] coordinates {(-0.04,94.28) (0.96,91.72) (1.96,90.32) (2.96,81.00)};
\addplot[openline, line width=1.15pt, mark=square*, mark size=2.4pt, mark options={draw=openline, fill=openline}] coordinates {(0.04,90.90) (1.04,85.83) (2.04,82.71) (3.04,69.73)};
\addplot[openline, line width=1.15pt, mark=*, mark size=2.6pt, mark options={draw=openline, fill=openline}] coordinates {(0.12,76.81) (1.12,71.38) (2.12,69.00) (3.12,52.82)};
\node[font=\figlabel\bfseries, text=closedline, anchor=west] at (axis cs:3.24,90.8) {Wispr};
\node[font=\figlabel\bfseries, text=closedline, anchor=west] at (axis cs:3.24,81.0) {Apple};
\node[font=\figlabel\bfseries, text=openline, anchor=west] at (axis cs:3.24,69.7) {Meta};
\node[font=\figlabel\bfseries, text=openline, anchor=west] at (axis cs:3.24,52.8) {Vosk};

\nextgroupplot[
  title={(b) Multivariable trait effects (controlling for country)},
  width=0.36\textwidth, xmin=-6.6, xmax=5.4, ymin=-1.18, ymax=4.75, y dir=reverse,
  xtick={-6,-4,-2,0,2,4}, xticklabel={\pgfmathprintnumber[assume math mode=true]{\tick}},
  ytick={0,1,2,3,4}, yticklabels={Starting age (+5y),Speaker age (+10y),Residence (+5y),Female vs.\ male,Academic style},
  yticklabel style={align=right, font=\figtick},
  xmajorgrids, grid style={gray!25},
  xlabel={Effect on accuracy (pts; right = higher)}]
\draw[dashed, black, line width=0.9pt] (axis cs:0,-1.18) -- (axis cs:0,4.75);
\draw[openfill, line width=5.5pt] (axis cs:-5.68,0) -- (axis cs:-2.44,0);
\draw[openfill, line width=5.5pt] (axis cs:-3.34,1) -- (axis cs:-0.64,1);
\draw[closedfill, line width=5.5pt] (axis cs:0.17,2) -- (axis cs:1.77,2);
\draw[basefill, line width=5.5pt] (axis cs:-0.19,3) -- (axis cs:4.26,3);
\draw[basefill, line width=5.5pt] (axis cs:-2.92,4) -- (axis cs:3.54,4);
\addplot[only marks, mark=*, mark size=2.4pt, mark options={draw=openline, fill=openline}] coordinates {(-4.06,0) (-1.99,1)};
\addplot[only marks, mark=*, mark size=2.4pt, mark options={draw=closedline, fill=closedline}] coordinates {(0.97,2)};
\addplot[only marks, mark=*, mark size=2.4pt, mark options={draw=baseline, fill=white, line width=1pt}] coordinates {(2.03,3) (0.31,4)};
\node[font=\figfont\fontsize{8.6}{9.6}\selectfont\bfseries, text=openline, anchor=south, fill=white, inner sep=0.8pt] at (axis cs:-4.06,-0.16) {$-$4.1};
\node[font=\figfont\fontsize{8.6}{9.6}\selectfont\bfseries, text=openline, anchor=south, fill=white, inner sep=0.8pt] at (axis cs:-1.99,0.84) {$-$2.0};
\node[font=\figfont\fontsize{8.6}{9.6}\selectfont\bfseries, text=closedline, anchor=south, fill=white, inner sep=0.8pt] at (axis cs:1.15,1.84) {$+$1.0};
\node[font=\figfont\fontsize{8.6}{9.6}\selectfont, text=baseline, anchor=south, fill=white, inner sep=0.8pt] at (axis cs:2.03,2.84) {$+$2.0};
\node[font=\figfont\fontsize{8.6}{9.6}\selectfont, text=baseline, anchor=south, fill=white, inner sep=0.8pt] at (axis cs:1.15,3.84) {$+$0.3};
\end{groupplot}
\end{tikzpicture}
\caption{Speaker background effects on non-native accuracy: starting-age trajectories with 95\% intervals (a) and multivariable GEE trait effects controlling for country and system, where filled points denote $p < .05$ and open circles are non-significant (b). \textbf{Takeaway:} Later onset and older speaker age lower accuracy while English-speaking residence raises it, yet country gaps survive among early starters.}
\label{fig:background}
\end{figure*}

\paragraph{Many non-native speakers match native accuracy, while severe failures concentrate in the non-native group} (Appendix Figure~\ref{fig:spread}). Group averages can falsely imply a uniform penalty on every accented speaker. Across all four engines, at least one in five non-native speakers matches or exceeds the typical native speaker, showing that disparities stem from a skewed lower tail. Severe breakdowns where over half the passage is misheard fall almost solely on non-native speakers on Vosk and solely on them on Meta, concentrating harm on a vulnerable subset.

\paragraph{Native English varieties themselves diverge within the baseline} (Figure~\ref{fig:native_var}). US and Australian speakers match across every engine, whereas UK speakers trail by roughly three points. On all four systems, UK speakers perform on par with Pakistani speakers and sit beside Pakistan and India below the pooled native mean, showing that recognizers track proximity to US training defaults rather than a strict native boundary.

\subsection{Variation across Countries}
\label{sec:countries}

\paragraph{Accuracy differs sharply by country rather than by random speaker variation} (Figures~\ref{fig:native_var} and~\ref{fig:map}; Table~\ref{tab:country}). A pooled regional average masks a 7- to 21-point country spread, largely because heavily represented cohorts like India pull the aggregate upward. Shuffling country labels rules out small-sample noise and shows systematic regional differences on every engine (Appendix~\ref{app:country}). Overall accuracy declines eastward from Pakistan, India, and Sri Lanka toward Bangladesh, Nepal, Cambodia, and Thailand.

\begin{figure*}[!t]
\centering
\begin{tikzpicture}[font=\figfont]
\begin{groupplot}[
  group style={group size=2 by 1, horizontal sep=1.95cm, yticklabels at=edge left},
  height=4.65cm, y dir=reverse,
  ytick={0,1,2,3}, yticklabels={Vosk,Meta,Apple,Wispr},
  ymin=-0.65, ymax=3.65, xmajorgrids, grid style={gray!25}, tick label style={font=\figtick},
  xticklabel={\pgfmathprintnumber[assume math mode=true]{\tick}},
  title style={yshift=-1pt, font=\figlabel\bfseries, align=center},
  xlabel style={font=\figlabel, yshift=-1pt}]

\nextgroupplot[
  title={(a) Native--non-native gap: word vs.\ character},
  width=0.45\textwidth, xmin=0, xmax=14.0, xtick={0,3,6,9,12},
  xlabel={Mean accuracy gap (pts; lower is fairer)}]
\fill[fill=openfill, draw=openline, line width=0.65pt] (axis cs:0,-0.35) rectangle (axis cs:11.22,-0.05);
\fill[fill=openfill, draw=openline, line width=0.65pt] (axis cs:0,0.65) rectangle (axis cs:6.26,0.95);
\fill[fill=openfill, draw=openline, line width=0.65pt] (axis cs:0,1.65) rectangle (axis cs:4.67,1.95);
\fill[fill=openfill, draw=openline, line width=0.65pt] (axis cs:0,2.65) rectangle (axis cs:2.01,2.95);
\fill[fill=gapa, draw=openline, line width=0.65pt] (axis cs:0,0.05) rectangle (axis cs:6.07,0.35);
\fill[fill=gapa, draw=openline, line width=0.65pt] (axis cs:0,1.05) rectangle (axis cs:3.14,1.35);
\fill[fill=gapa, draw=openline, line width=0.65pt] (axis cs:0,2.05) rectangle (axis cs:2.57,2.35);
\fill[fill=gapa, draw=openline, line width=0.65pt] (axis cs:0,3.05) rectangle (axis cs:0.91,3.35);
\node[font=\figtick\bfseries, anchor=west, text=openline] at (axis cs:11.45,-0.20) {11.2};
\node[font=\figtick, anchor=west, text=openline] at (axis cs:6.32,0.20) {6.1};
\node[font=\figtick\bfseries, anchor=west, text=openline] at (axis cs:6.50,0.80) {6.3};
\node[font=\figtick, anchor=west, text=openline] at (axis cs:3.38,1.20) {3.1};
\node[font=\figtick\bfseries, anchor=west, text=openline] at (axis cs:4.92,1.80) {4.7};
\node[font=\figtick, anchor=west, text=openline] at (axis cs:2.82,2.20) {2.6};
\node[font=\figtick\bfseries, anchor=west, text=openline] at (axis cs:2.26,2.80) {2.0};
\node[font=\figtick, anchor=west, text=openline] at (axis cs:1.16,3.20) {0.9};
\fill[fill=openfill, draw=openline, line width=0.65pt] (axis cs:5.8,2.24) rectangle (axis cs:6.9,2.54);
\node[font=\figtick\bfseries, anchor=west, text=black] at (axis cs:7.2,2.39) {Word (1$-$WER)};
\fill[fill=gapa, draw=openline, line width=0.65pt] (axis cs:5.8,2.76) rectangle (axis cs:6.9,3.06);
\node[font=\figtick, anchor=west, text=black] at (axis cs:7.2,2.91) {Char.\ (1$-$CER)};

\nextgroupplot[
  title={(b) Mean errors per 69-word clip},
  width=0.45\textwidth, xmin=0, xmax=30.0, xtick={0,5,10,15,20},
  xlabel={Mean word errors per clip (lower is better)}]
\fill[fill=basefill, draw=baseline, line width=0.65pt] (axis cs:0,-0.35) rectangle (axis cs:8.70,-0.05);
\fill[fill=headtint, draw=baseline, line width=0.65pt] (axis cs:8.70,-0.35) rectangle (axis cs:11.43,-0.05);
\fill[fill=basefill, draw=baseline, line width=0.65pt] (axis cs:0,0.65) rectangle (axis cs:2.93,0.95);
\fill[fill=headtint, draw=baseline, line width=0.65pt] (axis cs:2.93,0.65) rectangle (axis cs:4.93,0.95);
\fill[fill=basefill, draw=baseline, line width=0.65pt] (axis cs:0,1.65) rectangle (axis cs:1.27,1.95);
\fill[fill=headtint, draw=baseline, line width=0.65pt] (axis cs:1.27,1.65) rectangle (axis cs:2.34,1.95);
\fill[fill=basefill, draw=baseline, line width=0.65pt] (axis cs:0,2.65) rectangle (axis cs:0.30,2.95);
\fill[fill=headtint, draw=baseline, line width=0.65pt] (axis cs:0.30,2.65) rectangle (axis cs:0.90,2.95);
\fill[fill=openfill, draw=openline, line width=0.65pt] (axis cs:0,0.05) rectangle (axis cs:15.00,0.35);
\fill[fill=gapa, draw=openline, line width=0.65pt] (axis cs:15.00,0.05) rectangle (axis cs:19.17,0.35);
\fill[fill=openfill, draw=openline, line width=0.65pt] (axis cs:0,1.05) rectangle (axis cs:6.95,1.35);
\fill[fill=gapa, draw=openline, line width=0.65pt] (axis cs:6.95,1.05) rectangle (axis cs:9.25,1.35);
\fill[fill=openfill, draw=openline, line width=0.65pt] (axis cs:0,2.05) rectangle (axis cs:3.93,2.35);
\fill[fill=gapa, draw=openline, line width=0.65pt] (axis cs:3.93,2.05) rectangle (axis cs:5.57,2.35);
\fill[fill=openfill, draw=openline, line width=0.65pt] (axis cs:0,3.05) rectangle (axis cs:1.42,3.35);
\fill[fill=gapa, draw=openline, line width=0.65pt] (axis cs:1.42,3.05) rectangle (axis cs:2.28,3.35);
\node[font=\figtick, anchor=west, text=baseline] at (axis cs:11.9,-0.20) {11.4};
\node[font=\figtick\bfseries, anchor=west, text=openline] at (axis cs:19.7,0.20) {19.2};
\node[font=\figtick, anchor=west, text=baseline] at (axis cs:5.4,0.80) {4.9};
\node[font=\figtick\bfseries, anchor=west, text=openline] at (axis cs:9.75,1.20) {9.3};
\node[font=\figtick, anchor=west, text=baseline] at (axis cs:2.85,1.80) {2.3};
\node[font=\figtick\bfseries, anchor=west, text=openline] at (axis cs:6.05,2.20) {5.6};
\node[font=\figtick, anchor=west, text=baseline] at (axis cs:1.4,2.80) {0.9};
\node[font=\figtick\bfseries, anchor=west, text=openline] at (axis cs:2.85,3.20) {2.3};
\fill[fill=openfill, draw=openline, line width=0.65pt] (axis cs:11.0,1.42) rectangle (axis cs:12.8,1.70);
\node[font=\figfont\fontsize{9.2}{10.0}\selectfont\bfseries, anchor=west, text=openline] at (axis cs:13.3,1.56) {Non-native sub.};
\fill[fill=gapa, draw=openline, line width=0.65pt] (axis cs:11.0,1.94) rectangle (axis cs:12.8,2.22);
\node[font=\figfont\fontsize{9.2}{10.0}\selectfont, anchor=west, text=openline] at (axis cs:13.3,2.08) {Non-native del.+ins.};
\fill[fill=basefill, draw=baseline, line width=0.65pt] (axis cs:11.0,2.46) rectangle (axis cs:12.8,2.74);
\node[font=\figfont\fontsize{9.2}{10.0}\selectfont\bfseries, anchor=west, text=baseline] at (axis cs:13.3,2.60) {Native sub.};
\fill[fill=headtint, draw=baseline, line width=0.65pt] (axis cs:11.0,2.98) rectangle (axis cs:12.8,3.26);
\node[font=\figfont\fontsize{9.2}{10.0}\selectfont, anchor=west, text=baseline] at (axis cs:13.3,3.12) {Native del.+ins.};
\end{groupplot}
\end{tikzpicture}
\caption{Word versus character native--non-native accuracy gaps across systems (a) and per-clip error counts split into substitutions versus deletions plus insertions (b). \textbf{Takeaway:} Character gaps are half as wide because 81\% to 93\% of excess errors are near-miss word substitutions.}
\label{fig:cer_sdi}
\end{figure*}
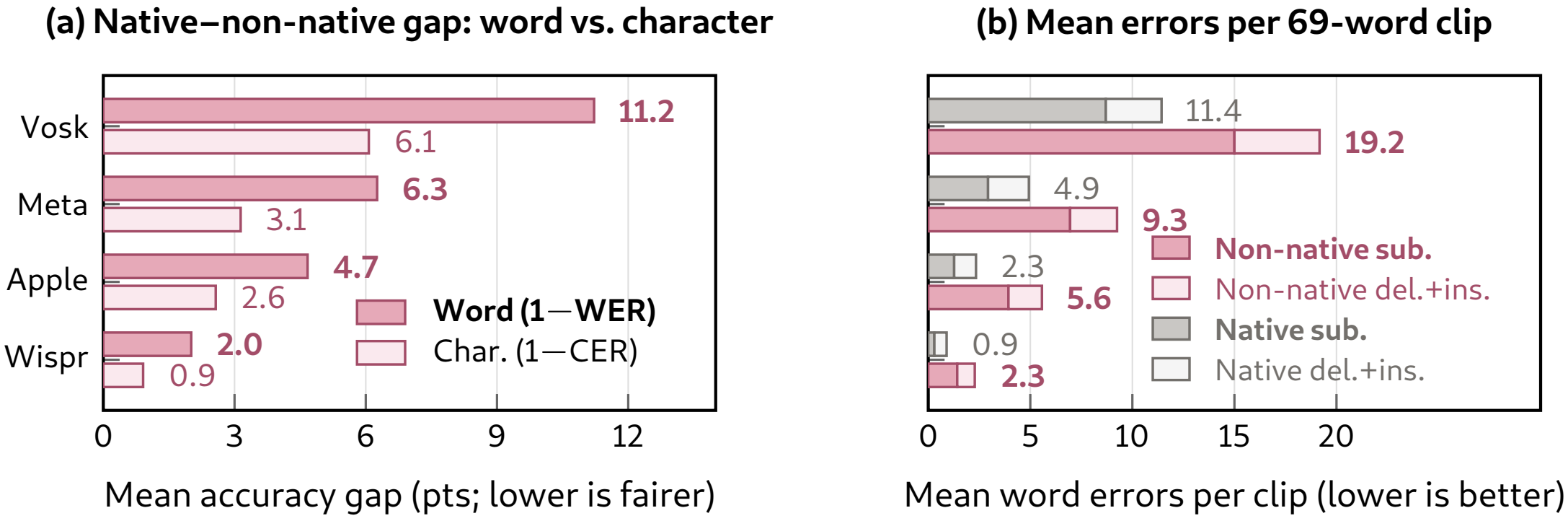

\paragraph{The top and bottom regional tiers stay consistent, while the lowest country shifts by system} (Figure~\ref{fig:native_var} and Table~\ref{tab:country}). Pakistan, India, and Sri Lanka stay closest to native accuracy on every engine, while Bangladesh, Nepal, Cambodia, and Thailand form a lower tier. Inside that lower tier, Thailand averages lowest on Apple, Vosk, and Meta whereas Cambodia averages lowest on Wispr. Since neighboring countries sit within a couple of points and Thailand and Cambodia do not separate reliably (Appendix~\ref{app:country}), single-engine country order is unstable even though the two-tier divide holds everywhere.

\paragraph{The same individual speakers struggle across every system.} Even where country order shifts slightly, speaker rankings align closely across engines (Appendix~\ref{app:details}). Roughly one in six non-native speakers falls in the bottom quartile on all four systems at once, about four times chance within countries. Seeing the same speakers struggle across offline, open-source, OS, and cloud tools points to shared acoustic and recording barriers rather than product quirks.

\begin{table}[t]
\centering
\small
\setlength{\tabcolsep}{3.5pt}\setlength{\aboverulesep}{0pt}\setlength{\belowrulesep}{0pt}\setlength{\extrarowheight}{1.0pt}
\begin{tabular}{w{l}{64pt}w{r}{18pt}*{4}{w{r}{23.6pt}}}
\toprule
\textbf{Group} & \textbf{\textit{n}} & \textbf{Apple} & \textbf{Vosk} & \textbf{Meta} & \textbf{Wispr} \\
 & & \scriptsize closed & \scriptsize open & \scriptsize open & \scriptsize closed \\
\midrule
Native English & 90 & 96.6 & 83.4 & 92.9 & 98.7 \\
\midrule
Pakistan & 31 & 95.0 & \cellcolor{gapa}78.2 & 91.1 & 98.7 \\
India & 124 & 94.0 & \cellcolor{gapa}75.8 & 90.5 & 98.1 \\
Sri Lanka & 12 & 91.9 & \cellcolor{gapa}77.2 & 88.0 & 96.3 \\
Cambodia & 8 & \cellcolor{gapb}86.0 & \cellcolor{gapb}67.9 & \cellcolor{gapb}81.9 & \cellcolor{gapa}\textbf{91.7} \\
Bangladesh & 19 & \cellcolor{gapa}89.3 & \cellcolor{gapb}62.3 & \cellcolor{gapb}80.8 & \cellcolor{gapa}93.1 \\
Nepal & 19 & \cellcolor{gapa}87.6 & \cellcolor{gapb}65.4 & \cellcolor{gapb}75.0 & 94.1 \\
Thailand & 23 & \cellcolor{gapb}\textbf{84.4} & \cellcolor{gapb}\textbf{57.3} & \cellcolor{gapb}\textbf{74.5} & \cellcolor{gapa}93.7 \\
\midrule
All non-native & 236 & 91.9 & 72.2 & 86.6 & 96.7 \\
Country mean & 7 & 89.8 & 69.2 & 83.1 & 95.1 \\
\bottomrule
\end{tabular}
\caption{Mean word accuracy (\%) by country (bold = lowest per system). Shaded cells drop \gap{a}{\,5--10\,} or \gap{b}{\,over 10\,} pts below native; country mean weights all seven equally.}
\label{tab:country}
\end{table}

\paragraph{Switching systems still leaves many speakers below usable accuracy} (Figure~\ref{fig:bestof4}). On Apple, Meta, and Wispr, non-native speakers fall below a practical 90\% usability bar more than twice as often as native speakers, far more often facing transcripts that need heavy editing (Figure~\ref{fig:bestof4}a). Even giving each speaker their strongest engine leaves a quarter to over a third of Bangladeshi, Thai, and Cambodian speakers below 90\%, versus almost none in India, Pakistan, or the native baseline (Figure~\ref{fig:bestof4}b). Switching products therefore fails to rescue the worst-served cohorts.

\researchtakeaway{1}{A single non-native average conceals up to a 21-point country spread, and even choosing each speaker's highest-scoring system leaves a quarter to three-eighths of Bangladeshi, Thai, and Cambodian speakers below 90\% accuracy.}

\subsection{Speaker Background}
\label{sec:background}

Since the same speakers fare poorly across every engine even within one country, we test whether individual acquisition history predicts accuracy controlling jointly for country and system.

\paragraph{Speakers who started English later are recognized less accurately} (Figure~\ref{fig:background}a). Accuracy declines steadily with later English onset across every engine, extending \citet{chan2022} to open- and closed-source systems. Speakers starting in late adolescence trail childhood learners by 8 to 24 points, consistent with stronger first-language transfer in later acquisition. Acquisition history still does not explain regional disparities away, as country gaps persist even among childhood starters with Thailand still lowest.

\begin{figure*}[!t]
\centering
\begin{tikzpicture}
\node[draw=black, line width=0.8pt, rounded corners=1.6pt, inner xsep=5pt, inner ysep=3pt] {%
\figfont\fontsize{9.2}{11.2}\selectfont\setlength{\tabcolsep}{0pt}%
\begin{tabular}{@{}p{38pt}>{\raggedright\arraybackslash}p{403pt}@{}}
\textbf{Apple} & Please call Stella. Ask her to bring \gap{a}{these} things with her from the store: Six \gap{b}{spoons} of \gap{a}{fresh} \gap{b}{snow} \gap{c}{peas}, five \gap{b}{thick} \gap{c}{slabs} of blue cheese, and maybe a snack for her brother Bob. We also need a small plastic \gap{a}{snake} and a big toy frog for the kids. She can scoop \gap{a}{these} things into three red bags, and we will go meet her Wednesday at the train station. \\\addlinespace[3pt]
\textbf{Vosk} & \gap{a}{Please} \gap{b}{call} \gap{a}{Stella}. \gap{a}{Ask} her to bring \gap{a}{these} things with her from the \gap{a}{store}: Six \gap{b}{spoons} of \gap{a}{fresh} \gap{a}{snow} \gap{a}{peas}, five \gap{b}{thick} \gap{a}{slabs} of blue cheese, and \gap{a}{maybe} a \gap{b}{snack} for her brother Bob. We also need a small plastic \gap{a}{snake} and a big \gap{c}{toy} \gap{a}{frog} for the \gap{b}{kids}. \gap{a}{She} can scoop \gap{a}{these} things into \gap{b}{three} red \gap{a}{bags}, and we will go meet her \gap{c}{Wednesday} \gap{a}{at} the train station. \\\addlinespace[3pt]
\textbf{Meta} & Please call \gap{a}{Stella}. \gap{a}{Ask} her to bring these things with her from the store: Six \gap{b}{spoons} of \gap{a}{fresh} snow \gap{c}{peas}, five \gap{a}{thick} \gap{c}{slabs} of blue \gap{a}{cheese}, and maybe a \gap{a}{snack} for her brother \gap{a}{Bob}. We also need a small plastic \gap{a}{snake} and a big \gap{a}{toy} \gap{b}{frog} for the \gap{b}{kids}. She can scoop these things into three \gap{a}{red} \gap{c}{bags}, and we will go meet her \gap{a}{Wednesday} at the \gap{a}{train} station. \\\addlinespace[3pt]
\textbf{Wispr} & Please call Stella. Ask her to bring these things with her from the store: Six spoons of fresh snow peas, five thick slabs of blue cheese, and maybe a snack for her brother Bob. We also need a small plastic \gap{a}{snake} and a big toy frog for the kids. She can scoop these things into three red bags, and we will go meet her Wednesday at the train station.
\end{tabular}};
\end{tikzpicture}
\caption{Passage words shaded by how much more often non-native than native speakers miss them: \gap{a}{\,10 to 20\,}, \gap{b}{\,20 to 30\,}, or \gap{c}{\,over 30\,} points (repeated words share one average). \textbf{Takeaway:} Non-native excess errors concentrate heavily on meaning-bearing nouns and adjectives.}
\label{fig:passage}
\end{figure*}

\paragraph{Speaker age and English-speaking residence add smaller independent effects} (Figure~\ref{fig:background}b). Modeling all five traits jointly with country and system controls separates correlated factors like current age, onset age, and time abroad. Later onset remains the strongest predictor, costing roughly four points per five-year delay, while older speaker age adds a smaller drop. Longer English-speaking residence modestly lifts accuracy, matching gradual phonetic accommodation, whereas gender and learning style show no independent effect (Appendix~\ref{app:details}).

\researchtakeaway{2}{Earlier English onset, younger speaker age, and longer English-speaking residence independently lift accuracy within countries, yet country disparities persist among childhood learners.}

\begin{table}[t]
\centering
\small
\setlength{\tabcolsep}{3.5pt}\setlength{\aboverulesep}{0pt}\setlength{\belowrulesep}{0pt}\setlength{\extrarowheight}{1.2pt}
\begin{tabular}{w{l}{64pt}w{r}{18pt}*{4}{w{r}{23.6pt}}}
\toprule
\textbf{Family} & \textbf{\textit{n}} & \textbf{Apple} & \textbf{Vosk} & \textbf{Meta} & \textbf{Wispr} \\
\midrule
Dravidian & 42 & 94.4 & \cellcolor{gapa}74.6 & 91.1 & 98.3 \\
Indo-Aryan & 159 & 92.8 & \cellcolor{gapa}74.2 & \cellcolor{gapa}87.7 & 97.0 \\
Austroasiatic & 8 & \cellcolor{gapb}86.1 & \cellcolor{gapb}67.9 & \cellcolor{gapb}81.9 & \cellcolor{gapa}91.7 \\
Kra-Dai & 23 & \cellcolor{gapb}84.4 & \cellcolor{gapb}57.3 & \cellcolor{gapb}74.5 & \cellcolor{gapa}93.7 \\
\midrule
Iranian & 2 & 97.1 & 81.9 & 91.3 & 100.0 \\
Sino-Tibetan & 2 & \cellcolor{gapb}76.8 & \cellcolor{gapb}44.2 & \cellcolor{gapb}53.6 & \cellcolor{gapa}91.3 \\
\bottomrule
\end{tabular}
\caption{Mean word accuracy (\%) by first-language family, ordered by four-system average. Shaded cells drop \gap{a}{\,5--10\,} or \gap{b}{\,over 10\,} pts below native. Families below the rule have two speakers.}
\label{tab:family}
\end{table}

\subsection{Effect of Language Resources and Families}
\label{sec:resources}

Since acquisition history leaves regional gaps intact, we examine four macro-level drivers: first-language text resources, language families, model size, and post-processing.

\paragraph{First-language text resources do not predict accuracy overall.} NLP work often treats written resource tiers \citep{joshi2020} as a proxy for model coverage. Splitting our 24 first languages into high- and low-resource tiers yields barely one median point of separation on any engine, with no reliable speaker- or language-clustered effect (Appendix~\ref{app:lang}). Written tiers measure first-language text volume rather than accented English speech.

\paragraph{Thai explains why written resource tiers fail to predict accented English accuracy.} Thai counts as high-resource under \citet{joshi2020} due to abundant online Thai text, yet Thai speakers sit at or near the bottom on every engine and pull down the high-resource mean. Setting Thai aside uncovers a clear low-resource drop across remaining languages, and recoding Thai as low-resource widens that gap everywhere (Appendix~\ref{app:lang}). First-language text volume therefore implies neither accented audio coverage nor sound alignment.

\paragraph{Language families separate South from Southeast Asia rather than within India} (Table~\ref{tab:family}). Grouping all 24 languages by family puts Dravidian and Indo-Aryan speakers closest to native accuracy, while Austroasiatic (Khmer) and Kra-Dai (Thai) speakers trail by 10 to 26 points on Apple, Vosk, and Meta. Within India, speakers of Dravidian and Indo-Aryan languages match across engines despite unrelated origins, showing that regional phonology matters more than written tiers.

\subsection{Model Scale and Post-Processing Bias}
\label{sec:scale_post}

\paragraph{Making Meta's model larger narrows average gaps without changing who fares worst} (Appendix Figure~\ref{fig:scale_post}a). Tripling Meta's model from 300M to 1B parameters tests whether scale alone erases accent gaps. Greater capacity acts like a rising tide, cutting the median native gap by two-thirds, yet country order barely shifts and Thailand stays last despite the largest gain (Appendix~\ref{app:scale}). Individual regressions also appear on a few Nepali clips, showing that scale lifts averages without closing regional disparities.

\paragraph{Automatic text reformatting unevenly lowers Wispr's accuracy for non-native speakers} (Appendix Figures~\ref{fig:scale_post}b and~\ref{fig:wispr_prose}). Unlike verbatim recognizers, Wispr Flow passes transcripts through an LLM post-processor that rewrites store items into bulleted lists while dropping or altering connecting words. Reformatting triggers nearly three times as often on non-native speech (16\% versus 6\%), hitting Sri Lankan, Cambodian, and Bangladeshi clips hardest and lowering accuracy whenever it fires. Scoring unformatted prose clips alone halves Wispr's native gap yet leaves country gaps intact, showing that post-processing compounds acoustic disparities rather than fully explaining them.

\researchtakeaway{3}{Regional gaps follow language-family sound systems rather than written resource tiers, preserve country order after tripling model size, and can be compounded by uneven LLM reformatting.}

\subsection{Error Patterns in Words and Sounds}
\label{sec:errors}

To see why disparities resist scaling and peak in Southeast Asia, we examine edit types, substitutions, and phonological transfer.

\paragraph{Character-level gaps are half as wide because excess errors are substitutions} (Figure~\ref{fig:cer_sdi}). Character-level scoring roughly halves the native--non-native gap on every engine (Figure~\ref{fig:cer_sdi}a), showing that decoders capture most of each word's phonetic form rather than dropping whole phrases. Splitting errors by edit type supports this view, as over four-fifths of excess non-native mistakes are word substitutions rather than deletions or insertions (Figure~\ref{fig:cer_sdi}b); small sound mismatches snap accented words onto nearby English ones.

\paragraph{Fluent substitutions disguise errors inside grammatical text} (Appendix Table~\ref{tab:words}). Meta routinely devoices word endings in non-native speech, turning ``slabs'' into ``slaps,'' ``peas'' into ``piece,'' ``bags'' into ``backs,'' and ``kids'' into ``kits'' far more often than for native speakers. Commercial language models catch some pairs from context, yet Apple still devoices ``slabs'' and merges ``she can'' into ``second'' for several Nepali speakers, while every engine turns ``snake'' into ``snack'' since both nouns fit the sentence. Such grammatical swaps easily escape review in captions or clinical notes.

\paragraph{Non-native errors fall primarily on meaning-bearing content words} (Figure~\ref{fig:passage} and Appendix Table~\ref{tab:words}). Across all four systems, excess non-native misses concentrate on content words like nouns, verbs, and adjectives rather than function words, distorting core sentence meaning. Raw error rates alone can mislead because native speakers also trigger artifacts like Vosk missing ``thick'' or Meta merging ``snow peas'' into ``snowpeas.'' Against that native baseline, words with unfamiliar consonants stand out sharply, with over half of non-native speakers missing ``slabs'' on Apple and Meta versus one in ten native speakers.

\begin{figure}[t]
\centering
\begin{tikzpicture}[font=\figfont]
\begin{axis}[width=0.86\columnwidth, height=7.58cm, xmode=log, log ticks with fixed point, xmin=0.55, xmax=4.2, ymin=-1.12, ymax=7.88, y dir=reverse,
  xtick={0.7,1,1.5,2,3}, xticklabels={0.7,1,1.5,2,3}, minor tick style={draw=none},
  ytick={0,1.15,2.30,3.45,4.95,6.10}, yticklabels={``th'' sounds\\(``thick''),Final clusters\\(``slabs''),Initial clusters\\(``fresh''),Final voiced\\(``bags''),Initial ``s''+C\\(``snow''),High vowels\\(``peas'')},
  yticklabel style={align=right, font=\figfont\fontsize{9.0}{9.8}\selectfont},
  xmajorgrids, grid style={gray!25}, tick label style={font=\figtick}, xlabel style={font=\figlabel, yshift=-1pt}, xlabel={Extra miss odds (odds ratio; right = harder)}]
\draw[dashed, black, line width=0.95pt] (axis cs:1,-1.12) -- (axis cs:1,6.68);
\draw[densely dotted, black!45, line width=0.7pt] (axis cs:0.55,4.18) -- (axis cs:4.2,4.18);
\node[font=\figfont\fontsize{9.0}{9.8}\selectfont\itshape, text=black!65, anchor=east, fill=white, inner sep=1pt] at (axis cs:4.02,-0.72) {L1-restricted consonants};
\node[font=\figfont\fontsize{9.0}{9.8}\selectfont\itshape, text=black!65, anchor=east, fill=white, inner sep=1pt] at (axis cs:4.02,4.52) {Controls};
\draw[basefill, line width=6.0pt] (axis cs:1.51,-0.19) -- (axis cs:2.79,-0.19);
\addplot[only marks, mark=*, mark size=2.45pt, mark options={draw=baseline, fill=baseline}] coordinates {(2.05,-0.19)};
\draw[basefill, line width=6.0pt] (axis cs:1.21,0.96) -- (axis cs:2.07,0.96);
\addplot[only marks, mark=*, mark size=2.45pt, mark options={draw=baseline, fill=baseline}] coordinates {(1.58,0.96)};
\draw[basefill, line width=6.0pt] (axis cs:1.25,2.11) -- (axis cs:1.98,2.11);
\addplot[only marks, mark=*, mark size=2.45pt, mark options={draw=baseline, fill=baseline}] coordinates {(1.57,2.11)};
\draw[basefill, line width=6.0pt] (axis cs:1.06,3.26) -- (axis cs:1.69,3.26);
\addplot[only marks, mark=*, mark size=2.45pt, mark options={draw=baseline, fill=baseline}] coordinates {(1.34,3.26)};
\draw[basefill, line width=6.0pt] (axis cs:0.98,4.76) -- (axis cs:1.46,4.76);
\addplot[only marks, mark=*, mark size=2.45pt, mark options={draw=baseline, fill=white, line width=1.1pt}] coordinates {(1.20,4.76)};
\draw[basefill, line width=6.0pt] (axis cs:0.61,5.91) -- (axis cs:1.00,5.91);
\addplot[only marks, mark=*, mark size=2.45pt, mark options={draw=baseline, fill=white, line width=1.1pt}] coordinates {(0.78,5.91)};
\draw[openfill, line width=6.0pt] (axis cs:1.86,0.19) -- (axis cs:3.68,0.19);
\addplot[only marks, mark=*, mark size=2.45pt, mark options={draw=openline, fill=openline}] coordinates {(2.61,0.19)};
\draw[openfill, line width=6.0pt] (axis cs:1.41,1.34) -- (axis cs:2.82,1.34);
\addplot[only marks, mark=*, mark size=2.45pt, mark options={draw=openline, fill=openline}] coordinates {(2.00,1.34)};
\draw[openfill, line width=6.0pt] (axis cs:1.30,2.49) -- (axis cs:2.18,2.49);
\addplot[only marks, mark=*, mark size=2.45pt, mark options={draw=openline, fill=openline}] coordinates {(1.68,2.49)};
\draw[openfill, line width=6.0pt] (axis cs:1.58,3.64) -- (axis cs:2.65,3.64);
\addplot[only marks, mark=*, mark size=2.45pt, mark options={draw=openline, fill=openline}] coordinates {(2.04,3.64)};
\draw[openfill, line width=6.0pt] (axis cs:1.04,5.14) -- (axis cs:1.70,5.14);
\addplot[only marks, mark=*, mark size=2.45pt, mark options={draw=openline, fill=openline}] coordinates {(1.33,5.14)};
\draw[openfill, line width=6.0pt] (axis cs:0.65,6.29) -- (axis cs:1.14,6.29);
\addplot[only marks, mark=*, mark size=2.45pt, mark options={draw=openline, fill=white, line width=1.1pt}] coordinates {(0.86,6.29)};
\node[font=\figfont\fontsize{8.8}{9.6}\selectfont\bfseries, text=baseline, anchor=west, fill=white, inner sep=1pt] at (axis cs:0.57,6.92) {Non-native vs.\ native};
\node[font=\figfont\fontsize{8.8}{9.6}\selectfont\bfseries, text=openline, anchor=west, fill=white, inner sep=1pt] at (axis cs:0.57,7.40) {Thai \& Khmer vs.\ other non-native};
\end{axis}
\end{tikzpicture}
\caption{Extra word-miss odds across six sound categories from a joint GEE controlling for word type and system (dashed line = 1, bars = 95\% CIs, open circles = non-significant after Holm correction). \textbf{Takeaway:} Restricted first-language consonants widen both gaps while shared high vowels do not.}
\label{fig:odds}
\end{figure}
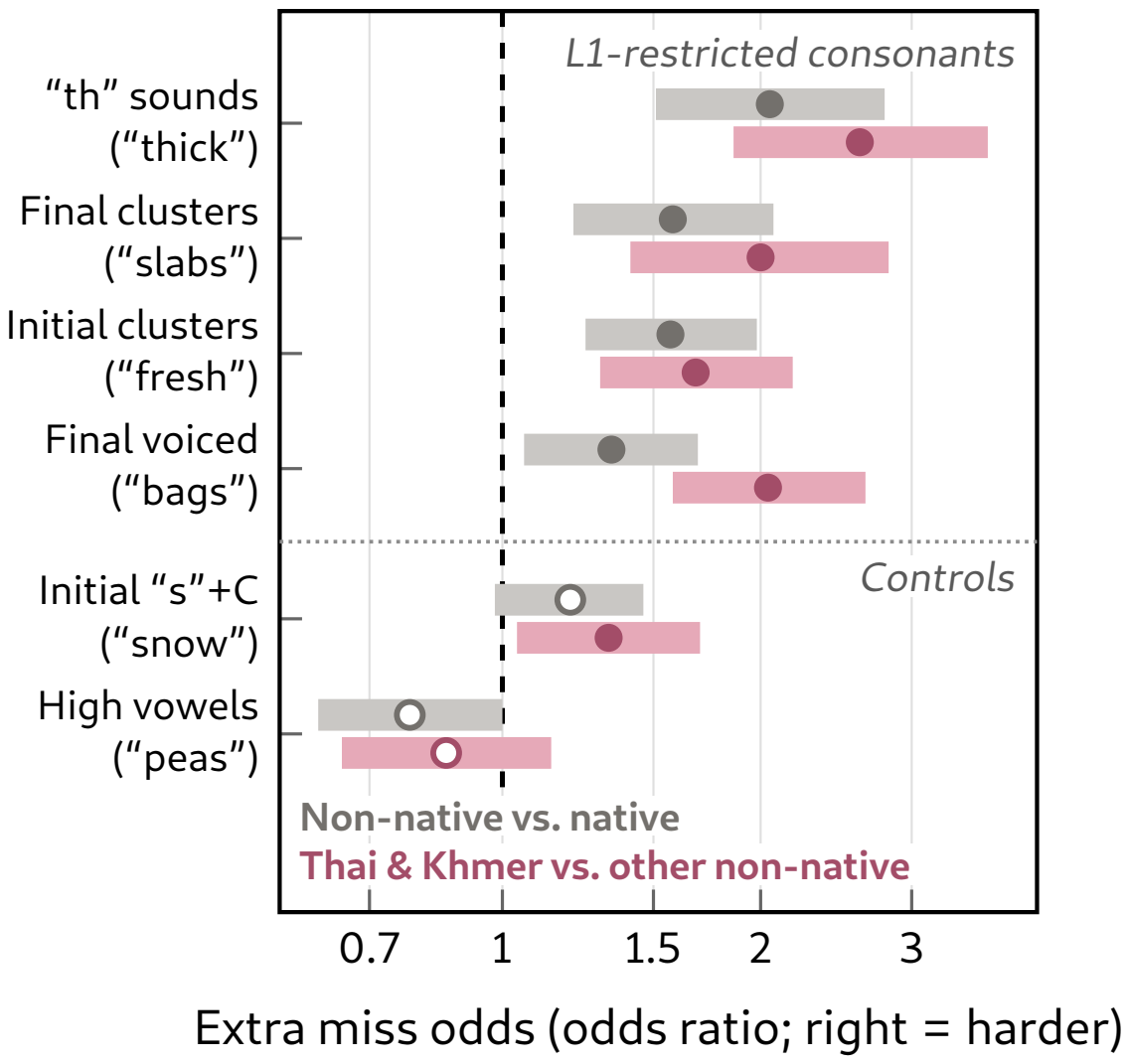

\paragraph{Word misses align with consonant contrasts absent from speakers' first languages} (Figure~\ref{fig:odds}). Jointly modeling all six sound categories while controlling for word type and system \citep{choe2022} shows that every restricted consonant contrast widens the non-native gap, spanning dental ``th'' (\textit{thick}, \textit{brother}), final clusters (\textit{slabs}, \textit{spoons}), non-``s'' initial clusters (\textit{fresh}, \textit{plastic}), and final voiced consonants (\textit{bags}, \textit{kids}). Rather than dropping one trailing sound, engines usually misdecode the whole word; on Vosk, under one in ten plural misses drop only ``-s,'' showing systematic first-language transfer.

\paragraph{Thai and Khmer speakers carry the steepest consonant barriers while shared vowels act as a clean control} (Figure~\ref{fig:odds}). Thai and Khmer speakers face the steepest extra risk across all four restricted consonant categories even relative to other non-native cohorts, especially on dental ``th'' and final voiced consonants. Neither language permits voiced obstruents or multi-consonant syllable codas \citep{phoible}, leaving endings like \textit{slabs} and \textit{bags} ambiguous to English-tuned decoders. Shared high vowels (\textit{peas}, \textit{meet}, \textit{six}) add no extra risk in either comparison, showing that generic audio quality alone does not explain the gap; omitting Vosk keeps final-cluster and final-voicing risk elevated (Appendix~\ref{app:details}).

\researchtakeaway{4}{Non-native disparities arise chiefly from near-miss substitutions on content words carrying consonants absent from speakers' first languages, creating fluent errors that escape casual review.}

\section{Conclusion}

Evaluating four ASR systems on 326 speakers reading one passage shows that pooled averages hide wide disparities across South and Southeast Asia. Accuracy varies across countries and native varieties, tracks onset age and first-language consonants rather than written text tiers, and resists product switching and larger scale. Excess errors appear mainly as fluent content-word substitutions on restricted consonants, compounded by uneven LLM reformatting. Fair benchmarking therefore needs disaggregated, multi-engine usability reporting alongside corpora targeting phonological transfer across underrepresented varieties, separating post-processing from acoustic decoding. Future work will evaluate spontaneous speech across diverse domains and interactive voice assistants.

\clearpage
\section*{Limitations}

\paragraph{Speakers and Recordings} Every speaker read one 69-word passage, capturing read rather than spontaneous speech, and uncontrolled Archive microphones prevent separating room acoustics from accent. Small subgroups (Cambodia $n = 8$, Sri Lanka $n = 12$, ten languages under five speakers) limit ranking precision, and US acoustic defaults in Apple and Vosk may depress UK scores (Australian speakers match US scores).

\paragraph{Systems and Scoring} Apple and Wispr are closed-source services with undisclosed data and updates, preventing attribution to specific corpora or architectures; Wispr also used single-run live desktop playback, adding run variance. Normalization standardizes digits, punctuation, and line breaks while leaving Wispr's bullet-list reformatting active (Section~\ref{sec:scale_post}).

\paragraph{Word-level and Follow-up Analyses} Each sound category covers seven to seventeen words from one passage, establishing associations rather than causal proof on unseen text. Follow-up checks on native varieties, best-system usability rates, speaker traits, cross-system overlap, model scaling, list reformatting, word type, and Thai exclusion were exploratory and merit confirmation on multi-passage corpora.

\bibliography{references_chahat}

\clearpage
\raggedbottom
\makeatletter\setlength{\@fptop}{0pt}\setlength{\@dblfptop}{0pt}\makeatother
\appendix

\section{Appendix}

We provide speaker-level score distributions and country checks (\S\ref{app:country}), per-language accuracy for all 24 first languages and resource-tier sensitivity checks (\S\ref{app:lang}), the hardest words (\S\ref{app:words}), statistical modeling details (\S\ref{app:details}), and full plots for model scaling and Wispr post-processing (\S\ref{app:scale}).

\subsection{Country Distributions and Robustness Checks}
\label{app:country}

\begin{figure*}[!t]
\centering
\begin{tikzpicture}[font=\figfont]
\begin{groupplot}[
  group style={group size=4 by 1, horizontal sep=13pt, yticklabels at=edge left},
  width=0.275\textwidth, height=4.35cm, xmin=-3, xmax=103, xtick={0,50,100},
  ytick={0,...,7}, yticklabels={Native English (90),Pakistan (31),India (124),Sri Lanka (12),Cambodia (8),Bangladesh (19),Nepal (19),Thailand (23)}, y dir=reverse, ymin=-0.6, ymax=7.6,
  ymajorgrids, grid style={gray!25}, tick label style={font=\figtick}, xticklabel={\pgfmathprintnumber[assume math mode=true]{\tick}}, title style={yshift=-5pt, font=\figlabel\bfseries, align=center},
  xlabel style={font=\figlabel},
  boxplot/box extend=0.66, boxplot/draw direction=x]

\nextgroupplot[title={\strut Apple}]
\addplot+[boxplot prepared={draw position=0, lower whisker=81.2, lower quartile=95.7, median=98.6, upper quartile=100.0, upper whisker=100.0}, solid, line width=0.8pt, draw=baseline, fill=basefill, mark=none] coordinates {};
\addplot+[boxplot prepared={draw position=1, lower whisker=81.2, lower quartile=92.8, median=95.7, upper quartile=98.6, upper whisker=100.0}, solid, line width=0.8pt, draw=closedline, fill=closedfill, mark=none] coordinates {};
\addplot+[boxplot prepared={draw position=2, lower whisker=55.1, lower quartile=92.8, median=95.7, upper quartile=97.1, upper whisker=100.0}, solid, line width=0.8pt, draw=closedline, fill=closedfill, mark=none] coordinates {};
\addplot+[boxplot prepared={draw position=3, lower whisker=55.1, lower quartile=92.8, median=96.4, upper quartile=97.5, upper whisker=100.0}, solid, line width=0.8pt, draw=closedline, fill=closedfill, mark=none] coordinates {};
\addplot+[boxplot prepared={draw position=4, lower whisker=75.4, lower quartile=78.3, median=87.7, upper quartile=91.7, upper whisker=97.1}, solid, line width=0.8pt, draw=closedline, fill=closedfill, mark=none] coordinates {};
\addplot+[boxplot prepared={draw position=5, lower whisker=63.8, lower quartile=86.2, median=94.2, upper quartile=97.1, upper whisker=100.0}, solid, line width=0.8pt, draw=closedline, fill=closedfill, mark=none] coordinates {};
\addplot+[boxplot prepared={draw position=6, lower whisker=52.2, lower quartile=85.5, median=92.8, upper quartile=94.2, upper whisker=97.1}, solid, line width=0.8pt, draw=closedline, fill=closedfill, mark=none] coordinates {};
\addplot+[boxplot prepared={draw position=7, lower whisker=66.7, lower quartile=78.3, median=85.5, upper quartile=90.6, upper whisker=97.1}, solid, line width=0.8pt, draw=closedline, fill=closedfill, mark=none] coordinates {};

\nextgroupplot[title={\strut Vosk}]
\addplot+[boxplot prepared={draw position=0, lower whisker=39.1, lower quartile=78.3, median=85.5, upper quartile=91.3, upper whisker=98.6}, solid, line width=0.8pt, draw=baseline, fill=basefill, mark=none] coordinates {};
\addplot+[boxplot prepared={draw position=1, lower whisker=43.5, lower quartile=73.2, median=78.3, upper quartile=85.5, upper whisker=97.1}, solid, line width=0.8pt, draw=openline, fill=openfill, mark=none] coordinates {};
\addplot+[boxplot prepared={draw position=2, lower whisker=29.0, lower quartile=69.6, median=76.1, upper quartile=84.1, upper whisker=95.7}, solid, line width=0.8pt, draw=openline, fill=openfill, mark=none] coordinates {};
\addplot+[boxplot prepared={draw position=3, lower whisker=15.9, lower quartile=79.7, median=84.1, upper quartile=85.9, upper whisker=92.8}, solid, line width=0.8pt, draw=openline, fill=openfill, mark=none] coordinates {};
\addplot+[boxplot prepared={draw position=4, lower whisker=49.3, lower quartile=53.6, median=62.3, upper quartile=84.8, upper whisker=94.2}, solid, line width=0.8pt, draw=openline, fill=openfill, mark=none] coordinates {};
\addplot+[boxplot prepared={draw position=5, lower whisker=14.5, lower quartile=50.7, median=58.0, upper quartile=83.3, upper whisker=89.9}, solid, line width=0.8pt, draw=openline, fill=openfill, mark=none] coordinates {};
\addplot+[boxplot prepared={draw position=6, lower whisker=13.0, lower quartile=64.5, median=73.9, upper quartile=79.0, upper whisker=89.9}, solid, line width=0.8pt, draw=openline, fill=openfill, mark=none] coordinates {};
\addplot+[boxplot prepared={draw position=7, lower whisker=23.2, lower quartile=47.8, median=56.5, upper quartile=68.8, upper whisker=85.5}, solid, line width=0.8pt, draw=openline, fill=openfill, mark=none] coordinates {};

\nextgroupplot[title={\strut Meta}]
\addplot+[boxplot prepared={draw position=0, lower whisker=73.9, lower quartile=90.2, median=94.2, upper quartile=95.7, upper whisker=100.0}, solid, line width=0.8pt, draw=baseline, fill=basefill, mark=none] coordinates {};
\addplot+[boxplot prepared={draw position=1, lower whisker=79.7, lower quartile=87.0, median=91.3, upper quartile=97.1, upper whisker=100.0}, solid, line width=0.8pt, draw=openline, fill=openfill, mark=none] coordinates {};
\addplot+[boxplot prepared={draw position=2, lower whisker=47.8, lower quartile=88.4, median=91.3, upper quartile=94.2, upper whisker=100.0}, solid, line width=0.8pt, draw=openline, fill=openfill, mark=none] coordinates {};
\addplot+[boxplot prepared={draw position=3, lower whisker=46.4, lower quartile=89.5, median=92.0, upper quartile=94.2, upper whisker=95.7}, solid, line width=0.8pt, draw=openline, fill=openfill, mark=none] coordinates {};
\addplot+[boxplot prepared={draw position=4, lower whisker=71.0, lower quartile=76.4, median=79.7, upper quartile=87.7, upper whisker=95.7}, solid, line width=0.8pt, draw=openline, fill=openfill, mark=none] coordinates {};
\addplot+[boxplot prepared={draw position=5, lower whisker=23.2, lower quartile=79.0, median=84.1, upper quartile=90.6, upper whisker=98.6}, solid, line width=0.8pt, draw=openline, fill=openfill, mark=none] coordinates {};
\addplot+[boxplot prepared={draw position=6, lower whisker=0.0, lower quartile=80.4, median=87.0, upper quartile=89.9, upper whisker=97.1}, solid, line width=0.8pt, draw=openline, fill=openfill, mark=none] coordinates {};
\addplot+[boxplot prepared={draw position=7, lower whisker=58.0, lower quartile=68.1, median=73.9, upper quartile=82.6, upper whisker=88.4}, solid, line width=0.8pt, draw=openline, fill=openfill, mark=none] coordinates {};

\nextgroupplot[title={\strut Wispr}]
\addplot+[boxplot prepared={draw position=0, lower whisker=89.9, lower quartile=97.1, median=100.0, upper quartile=100.0, upper whisker=100.0}, solid, line width=0.8pt, draw=baseline, fill=basefill, mark=none] coordinates {};
\addplot+[boxplot prepared={draw position=1, lower whisker=92.8, lower quartile=97.8, median=100.0, upper quartile=100.0, upper whisker=100.0}, solid, line width=0.8pt, draw=closedline, fill=closedfill, mark=none] coordinates {};
\addplot+[boxplot prepared={draw position=2, lower whisker=72.5, lower quartile=97.1, median=100.0, upper quartile=100.0, upper whisker=100.0}, solid, line width=0.8pt, draw=closedline, fill=closedfill, mark=none] coordinates {};
\addplot+[boxplot prepared={draw position=3, lower whisker=71.0, lower quartile=96.7, median=98.6, upper quartile=100.0, upper whisker=100.0}, solid, line width=0.8pt, draw=closedline, fill=closedfill, mark=none] coordinates {};
\addplot+[boxplot prepared={draw position=4, lower whisker=81.2, lower quartile=86.2, median=94.2, upper quartile=96.0, upper whisker=100.0}, solid, line width=0.8pt, draw=closedline, fill=closedfill, mark=none] coordinates {};
\addplot+[boxplot prepared={draw position=5, lower whisker=72.5, lower quartile=89.9, median=95.7, upper quartile=99.3, upper whisker=100.0}, solid, line width=0.8pt, draw=closedline, fill=closedfill, mark=none] coordinates {};
\addplot+[boxplot prepared={draw position=6, lower whisker=49.3, lower quartile=95.7, median=97.1, upper quartile=99.3, upper whisker=100.0}, solid, line width=0.8pt, draw=closedline, fill=closedfill, mark=none] coordinates {};
\addplot+[boxplot prepared={draw position=7, lower whisker=78.3, lower quartile=90.6, median=95.7, upper quartile=98.6, upper whisker=100.0}, solid, line width=0.8pt, draw=closedline, fill=closedfill, mark=none] coordinates {};
\end{groupplot}
\node[font=\figlabel] at ($(group c1r1.south)!0.5!(group c4r1.south)-(0,0.72cm)$) {Word accuracy (\%, higher is better)};
\end{tikzpicture}
\caption{Word accuracy distributions by country (grey = native, lavender = closed-source, rose = open-source; box = middle half, line = median, whiskers = extremes; $n$ in parentheses). \textbf{Takeaway:} Individual speakers overlap widely across groups, yet long lower tails persist for Bangladesh, Nepal, Cambodia, and Thailand.}
\label{fig:spread}
\end{figure*}
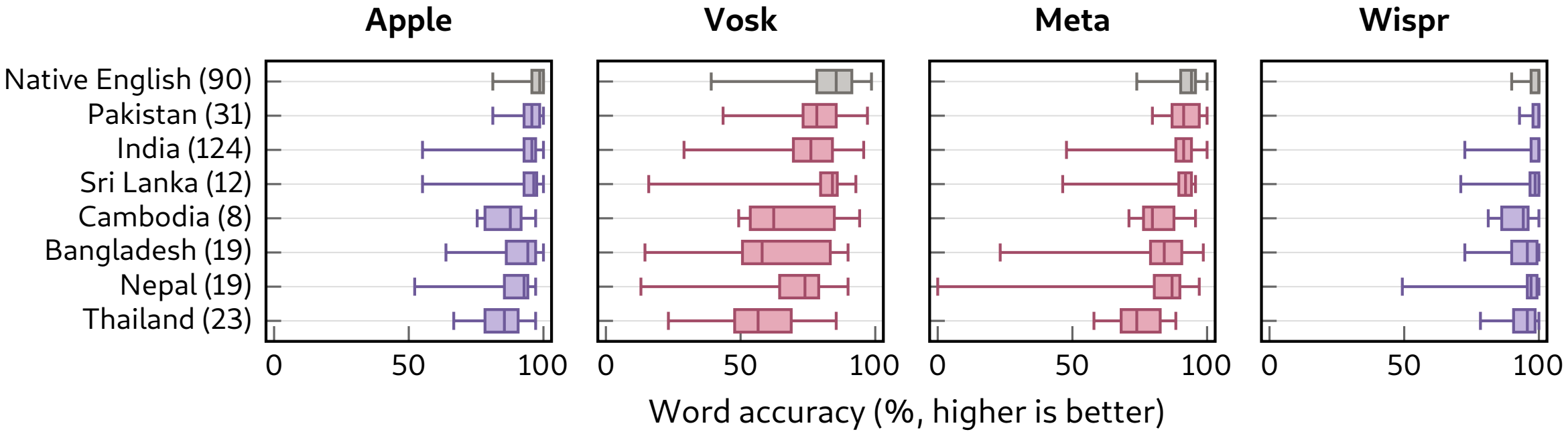

\paragraph{Equal Country Weighting} India accounts for 53\% of non-native speakers in our sample. Weighting all seven countries equally widens the native--non-native mean gap from 2.0--11.2 points to 3.6--14.3 points across the four systems (Table~\ref{tab:country}). The highest-scoring country sits within 5.2 points of native speakers on every engine, whereas the lowest sits 7 to 26 points below; Figure~\ref{fig:spread} displays full speaker-level accuracy distributions across all four systems.

\paragraph{Permutation and Rank Checks} Across the seven countries, Kruskal-Wallis tests confirm country differences on every system (all $p < .0001$). Randomly permuting country labels across the 236 non-native speakers yields an average max--min country spread of 3.8 to 10.7 points (versus observed spreads of 7.0 to 20.9 points), and the observed spread exceeds the 95th percentile of the null distribution on every engine. In pairwise lower-tier comparisons, Thailand and Cambodia differ by 1.6 points on Apple and Thailand and Nepal differ by 0.4 points on Meta; Thailand and Cambodia show no significant pairwise difference on any system (Mann-Whitney, all uncorrected $p \geq .06$).

\paragraph{Subgroup Native Baselines and Near-Empty Clips} The native--non-native gap holds for South Asian speakers alone and against UK and Australian native baselines alone on Apple, Vosk, and Meta (all $p < .001$), while Wispr's small gap is marginal ($p = .08$ and $.07$). On Meta, two Nepali recordings returned near-empty transcripts (0.0\% and 4.3\% accuracy) and are retained in all main analyses; excluding them raises Nepal's Meta mean from 75.0\% to 83.5\% while leaving its median unchanged at 87.0\%.

\subsection{Accuracy by First Language}
\label{app:lang}

Table~\ref{tab:language} reports mean accuracy for all 24 first languages. Four languages absent from \citet{joshi2020} (Pahari, Sylheti, Chittagonian, and Hindko) are assigned class 0. Among the 14 languages with at least five speakers, Thai and Khmer sit lowest, while high-resource Tamil and low-resource Marathi lead the ranking. Within India, languages with at least five speakers differ significantly only on Wispr (Kruskal-Wallis, Bonferroni-corrected $p = .028$; other systems $p \geq .57$), and Dravidian ($n = 40$) versus Indo-Aryan ($n = 83$) speakers inside India show no significant difference on any system (all Mann-Whitney $p \geq .060$).

\paragraph{Resource-Tier Sensitivity Checks} Under \citet{joshi2020}, high-resource (classes 3--5) and low-resource (classes 0--2) speakers differ by at most 1.4 median points (all Mann-Whitney $p \geq .34$). A pooled speaker-clustered GEE agrees ($p = .20$), as do language-clustered models ($p = .53$) and a stricter 0--1 cutoff ($p = .08$ by speaker, $p = .29$ by language). Setting Thai speakers aside reveals a 4.2-point low-resource drop ($p < .001$ by speaker; $p = .005$ by language), and recoding Thai as low-resource widens it to 5.6 points across every engine (corrected $p \leq .039$).

\begin{table}[H]
\centering
\small
\setlength{\tabcolsep}{3pt}\setlength{\aboverulesep}{0pt}\setlength{\belowrulesep}{0pt}\setlength{\extrarowheight}{1.1pt}
\begin{tabular}{llrrrrr}
\toprule
\textbf{Language} & \textbf{Resource} & \textbf{\textit{n}} & \textbf{Apple} & \textbf{Vosk} & \textbf{Meta} & \textbf{Wispr} \\
\midrule
Tamil & High & 13 & 96.0 & 79.6 & 92.8 & 99.6 \\
Marathi & Low & 11 & 95.9 & 80.5 & 92.0 & 98.6 \\
Hindi & High & 33 & 95.3 & \cellcolor{gapa}77.8 & 92.9 & 99.0 \\
Urdu & High & 25 & 94.5 & 80.4 & 91.5 & 98.4 \\
Malayalam & Low & 7 & 95.4 & \cellcolor{gapa}74.5 & 91.5 & 98.8 \\
Kannada & Low & 8 & 92.8 & \cellcolor{gapb}72.5 & 90.4 & 98.9 \\
Gujarati & Low & 16 & 92.8 & \cellcolor{gapa}75.5 & 88.7 & 97.6 \\
Telugu & Low & 14 & 93.3 & \cellcolor{gapb}71.2 & 89.9 & 96.7 \\
Sinhala & Low & 10 & \cellcolor{gapa}91.0 & \cellcolor{gapa}75.5 & \cellcolor{gapa}86.8 & 95.8 \\
Bengali & High & 22 & 93.3 & \cellcolor{gapb}70.1 & \cellcolor{gapa}87.4 & 95.7 \\
Punjabi & Low & 12 & 91.8 & \cellcolor{gapb}68.7 & \cellcolor{gapb}85.4 & 95.8 \\
Nepali & Low & 18 & \cellcolor{gapa}88.8 & \cellcolor{gapb}68.0 & \cellcolor{gapb}77.5 & 94.4 \\
Khmer & Low & 8 & \cellcolor{gapb}86.1 & \cellcolor{gapb}67.9 & \cellcolor{gapb}81.9 & \cellcolor{gapa}91.7 \\
Thai & High & 23 & \cellcolor{gapb}84.4 & \cellcolor{gapb}57.3 & \cellcolor{gapb}74.5 & \cellcolor{gapa}93.7 \\
\midrule
Pahari & Low & 2 & 97.1 & 79.7 & 95.7 & 100.0 \\
Pashto & Low & 2 & 97.1 & 81.9 & 91.3 & 100.0 \\
Hindko & Low & 1 & 98.6 & \cellcolor{gapa}78.3 & 89.9 & 100.0 \\
Konkani & Low & 4 & 92.8 & \cellcolor{gapa}74.3 & 89.1 & 97.5 \\
Sindhi & Low & 1 & \cellcolor{gapa}89.9 & \cellcolor{gapb}72.5 & \cellcolor{gapa}84.1 & 97.1 \\
Tibetan & Low & 1 & \cellcolor{gapa}87.0 & \cellcolor{gapb}71.0 & \cellcolor{gapb}76.8 & 94.2 \\
Oriya & Low & 2 & \cellcolor{gapb}80.4 & \cellcolor{gapb}65.2 & \cellcolor{gapb}80.4 & \cellcolor{gapa}93.5 \\
Chittagonian & Low & 1 & \cellcolor{gapb}65.2 & \cellcolor{gapb}14.5 & \cellcolor{gapb}50.7 & \cellcolor{gapb}72.5 \\
Newar & Low & 1 & \cellcolor{gapb}66.7 & \cellcolor{gapb}17.4 & \cellcolor{gapb}30.4 & \cellcolor{gapb}88.4 \\
Sylheti & Low & 1 & \cellcolor{gapb}63.8 & \cellcolor{gapb}26.1 & \cellcolor{gapb}23.2 & \cellcolor{gapb}85.5 \\
\bottomrule
\end{tabular}
\caption{Mean word accuracy (\%) by first language, sorted by four-system average. Shaded cells drop \gap{a}{\,5--10\,} or \gap{b}{\,over 10\,} pts below native. Languages below the second rule have under five speakers.}
\label{tab:language}
\end{table}

\subsection{Hardest Words}
\label{app:words}

Table~\ref{tab:words} lists the six passage words showing significant non-native gaps on at least two engines, complementing the full passage error map in Figure~\ref{fig:passage}. Excess misses cluster on meaning-bearing nouns and adjectives carrying final consonant clusters or voiced endings, whereas Vosk also shows wide gaps on items like ``toy'' and ``Wednesday.''

\begin{table}[H]
\centering
\small
\setlength{\tabcolsep}{4pt}\setlength{\aboverulesep}{0pt}\setlength{\belowrulesep}{0pt}\setlength{\extrarowheight}{1.4pt}
\begin{tabular}{lrrrr}
\toprule
\textbf{Word} & \textbf{Apple} & \textbf{Vosk} & \textbf{Meta} & \textbf{Wispr} \\
\midrule
spoons & \textbf{31 / 8} & \textbf{68 / 46} & \textbf{35 / 9} & 2 / 0 \\
peas & \textbf{39 / 8} & 39 / 28 & \textbf{92 / 57} & 6 / 0 \\
thick & \textbf{25 / 2} & \textbf{93 / 67} & 23 / 7 & 6 / 1 \\
slabs & \textbf{58 / 11} & 48 / 33 & \textbf{53 / 10} & 6 / 0 \\
snake & \textbf{17 / 2} & 30 / 11 & \textbf{22 / 4} & \textbf{17 / 2} \\
kids & 6 / 0 & \textbf{21 / 0} & \textbf{23 / 2} & 4 / 0 \\
\bottomrule
\end{tabular}
\caption{Speakers missing each word (\%, non-native / native). Bold entries mark significant gaps (Fisher's test, Bonferroni-corrected over 55 words and four systems); words with at least two significant gaps are listed.}
\label{tab:words}
\end{table}

\subsection{Statistical Modeling Details}
\label{app:details}

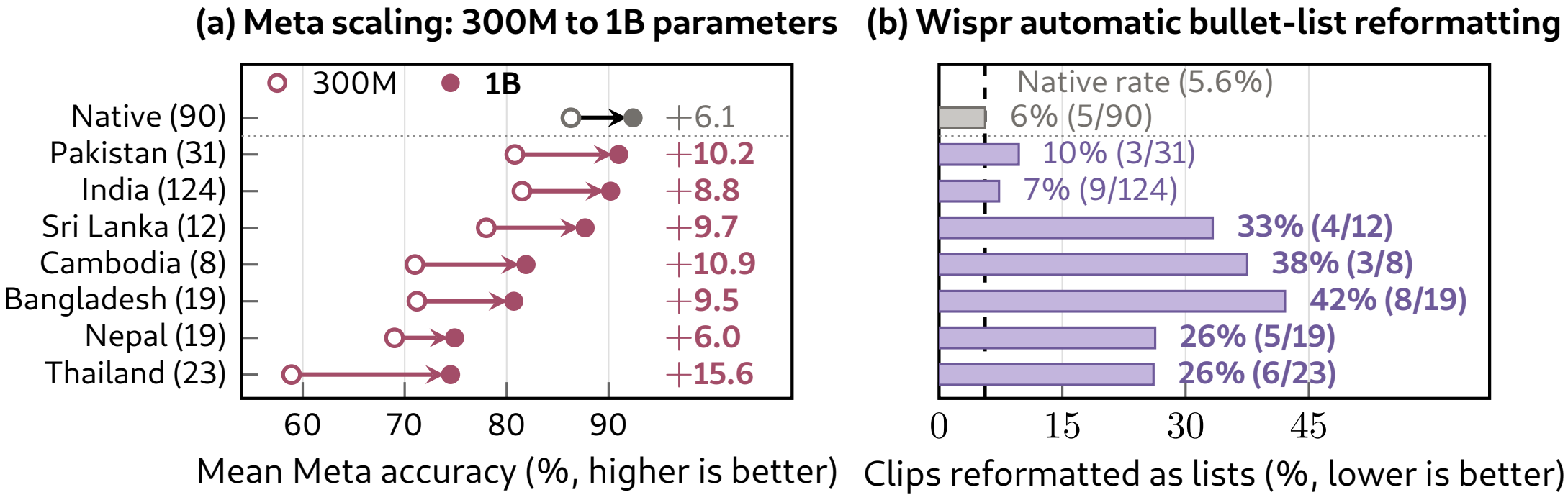
\begin{figure*}[!t]
\centering
\begin{tikzpicture}[font=\figfont]
\begin{groupplot}[
  group style={group size=2 by 1, horizontal sep=1.35cm, yticklabels at=edge left},
  height=4.65cm, y dir=reverse,
  ytick={0,1,2,3,4,5,6,7}, yticklabels={Native (90),Pakistan (31),India (124),Sri Lanka (12),Cambodia (8),Bangladesh (19),Nepal (19),Thailand (23)},
  ymin=-1.45, ymax=7.65, xmajorgrids, grid style={gray!25}, tick label style={font=\figtick},
  title style={yshift=-4pt, font=\figlabel\bfseries, align=center},
  xlabel style={font=\figlabel, yshift=2pt}]

\nextgroupplot[
  title={(a) Meta scaling: 300M to 1B parameters},
  width=0.415\textwidth, xmin=54, xmax=108, xtick={60,70,80,90},
  xticklabel={\pgfmathprintnumber[assume math mode=true]{\tick}},
  xlabel={Mean Meta accuracy (\%, higher is better)}]
\draw[densely dotted, black!45, line width=0.6pt] (axis cs:54,0.5) -- (axis cs:108,0.5);
\draw[baseline, line width=1.15pt, ->, >=stealth] (axis cs:86.3,0) -- (axis cs:91.8,0);
\draw[openline, line width=1.15pt, ->, >=stealth] (axis cs:80.8,1) -- (axis cs:90.4,1);
\draw[openline, line width=1.15pt, ->, >=stealth] (axis cs:81.5,2) -- (axis cs:89.6,2);
\draw[openline, line width=1.15pt, ->, >=stealth] (axis cs:78.0,3) -- (axis cs:87.1,3);
\draw[openline, line width=1.15pt, ->, >=stealth] (axis cs:71.0,4) -- (axis cs:81.3,4);
\draw[openline, line width=1.15pt, ->, >=stealth] (axis cs:71.2,5) -- (axis cs:80.1,5);
\draw[openline, line width=1.15pt, ->, >=stealth] (axis cs:69.0,6) -- (axis cs:74.3,6);
\draw[openline, line width=1.15pt, ->, >=stealth] (axis cs:58.9,7) -- (axis cs:73.9,7);
\addplot[only marks, mark=*, mark size=2.2pt, mark options={draw=baseline, fill=white, line width=1pt}] coordinates {(86.3,0)};
\addplot[only marks, mark=*, mark size=2.2pt, mark options={draw=openline, fill=white, line width=1pt}] coordinates {(80.8,1) (81.5,2) (78.0,3) (71.0,4) (71.2,5) (69.0,6) (58.9,7)};
\addplot[only marks, mark=*, mark size=2.3pt, mark options={draw=baseline, fill=baseline}] coordinates {(92.4,0)};
\addplot[only marks, mark=*, mark size=2.3pt, mark options={draw=openline, fill=openline}] coordinates {(91.0,1) (90.2,2) (87.7,3) (81.9,4) (80.7,5) (74.9,6) (74.5,7)};
\node[font=\figtick, text=baseline, anchor=west] at (axis cs:94.0,0) {$+$6.1};
\node[font=\figtick\bfseries, text=openline, anchor=west] at (axis cs:94.0,1) {$+$10.2};
\node[font=\figtick\bfseries, text=openline, anchor=west] at (axis cs:94.0,2) {$+$8.8};
\node[font=\figtick\bfseries, text=openline, anchor=west] at (axis cs:94.0,3) {$+$9.7};
\node[font=\figtick\bfseries, text=openline, anchor=west] at (axis cs:94.0,4) {$+$10.9};
\node[font=\figtick\bfseries, text=openline, anchor=west] at (axis cs:94.0,5) {$+$9.5};
\node[font=\figtick\bfseries, text=openline, anchor=west] at (axis cs:94.0,6) {$+$6.0};
\node[font=\figtick\bfseries, text=openline, anchor=west] at (axis cs:94.0,7) {$+$15.6};
\draw[openline, fill=white, line width=1pt] (axis cs:57.5,-0.95) circle[radius=2.1pt];
\node[font=\figtick, text=black, anchor=west] at (axis cs:59.5,-0.95) {300M};
\draw[openline, fill=openline] (axis cs:74.5,-0.95) circle[radius=2.2pt];
\node[font=\figtick\bfseries, text=black, anchor=west] at (axis cs:76.5,-0.95) {1B};

\nextgroupplot[
  title={(b) Wispr automatic bullet-list reformatting},
  width=0.415\textwidth, xmin=0, xmax=67, xtick={0,15,30,45},
  xlabel={Clips reformatted as lists (\%, lower is better)}]
\draw[densely dotted, black!45, line width=0.6pt] (axis cs:0,0.5) -- (axis cs:67,0.5);
\draw[dashed, baseline, line width=0.85pt] (axis cs:5.6,-1.45) -- (axis cs:5.6,7.65);
\fill[fill=basefill, draw=baseline, line width=0.6pt] (axis cs:0,-0.28) rectangle (axis cs:5.6,0.28);
\fill[fill=closedfill, draw=closedline, line width=0.6pt] (axis cs:0,0.72) rectangle (axis cs:9.7,1.28);
\fill[fill=closedfill, draw=closedline, line width=0.6pt] (axis cs:0,1.72) rectangle (axis cs:7.3,2.28);
\fill[fill=closedfill, draw=closedline, line width=0.6pt] (axis cs:0,2.72) rectangle (axis cs:33.3,3.28);
\fill[fill=closedfill, draw=closedline, line width=0.6pt] (axis cs:0,3.72) rectangle (axis cs:37.5,4.28);
\fill[fill=closedfill, draw=closedline, line width=0.6pt] (axis cs:0,4.72) rectangle (axis cs:42.1,5.28);
\fill[fill=closedfill, draw=closedline, line width=0.6pt] (axis cs:0,5.72) rectangle (axis cs:26.3,6.28);
\fill[fill=closedfill, draw=closedline, line width=0.6pt] (axis cs:0,6.72) rectangle (axis cs:26.1,7.28);
\node[font=\figtick, anchor=west, text=baseline] at (axis cs:6.8,0) {6\% (5/90)};
\node[font=\figtick, anchor=west, text=closedline] at (axis cs:10.9,1) {10\% (3/31)};
\node[font=\figtick, anchor=west, text=closedline] at (axis cs:8.5,2) {7\% (9/124)};
\node[font=\figtick\bfseries, anchor=west, text=closedline] at (axis cs:34.5,3) {33\% (4/12)};
\node[font=\figtick\bfseries, anchor=west, text=closedline] at (axis cs:38.7,4) {38\% (3/8)};
\node[font=\figtick\bfseries, anchor=west, text=closedline] at (axis cs:43.3,5) {42\% (8/19)};
\node[font=\figtick\bfseries, anchor=west, text=closedline] at (axis cs:27.5,6) {26\% (5/19)};
\node[font=\figtick\bfseries, anchor=west, text=closedline] at (axis cs:27.3,7) {26\% (6/23)};
\node[font=\figtick, text=baseline, anchor=west] at (axis cs:7.6,-0.95) {Native rate (5.6\%)};
\end{groupplot}
\end{tikzpicture}
\caption{Design-level effects across countries: Meta accuracy from 300M (open circles) to 1B parameters (filled circles) with gains on the right (a), and share of clips Wispr Flow rewrites into bulleted lists compared with the native rate (b). \textbf{Takeaway:} Larger scale narrows the average gap yet keeps Thailand last, while Wispr's list reformatting hits Bangladesh, Cambodia, and Sri Lanka up to seven times as often as native speakers.}
\label{fig:scale_post}
\end{figure*}

\paragraph{Word Type} Function words are \textit{her, to, these, with, from, the, of, and, a, for, we, also, she, can, into, will, at}; all remaining words are content words. Non-native miss rates exceed native rates by 3 to 13 points on content words versus 1 to 3 points on function words (Mann-Whitney on per-speaker content-minus-function miss differences, all $p < .01$).

\paragraph{Formatting Normalization} Apple and Wispr occasionally write numerals for spoken digits, and Wispr reformats 38 non-native (16.1\%) and 5 native (5.6\%) transcripts into bulleted lists (Fisher's $p = .010$). Normalizing digits, line breaks, and punctuation alters the native--non-native mean gap by at most 1.1 points (Wispr, 3.1 to 2.0).

\paragraph{Interpreting and Estimating Phonological Odds Ratios} Miss odds equal misses divided by correct words (one miss per four correct words gives 0.25), and an odds ratio divides one group's odds by another's. Figure~\ref{fig:odds} reports extra sound-category difficulty beyond word type: doubling native odds on average and reaching $2.6\times$ on final clusters yields an interaction odds ratio of $2.6 / 2 = 1.3$. A joint logistic GEE across all four systems, clustered by speaker with system fixed effects, models whether speaker $i$ misses word $w$ on system $s$:
\vspace{12pt}
\begin{equation}
\begin{aligned}
\log \frac{\eqnmarkbox[openline]{pprob}{p_{iws}}}{1 - p_{iws}} &= \beta_0 + \beta_1 \eqnmarkbox[closedline]{grp}{G_i} + \eqnmarkbox[baseline]{syseff}{\gamma_s} \\
&\;+ \sum_{k}\bigl(\beta_{2k} \eqnmarkbox[baseline]{feat}{F_{wk}} + \eqnmarkbox[openline]{inter}{\beta_{3k}} G_i F_{wk}\bigr),
\end{aligned}
\end{equation}
\annotate[yshift=0.50em]{above,left}{pprob}{miss prob.}
\annotate[yshift=0.50em]{above,left}{grp}{group}
\annotate[yshift=0.50em]{above,right}{syseff}{system}
\annotate[yshift=-0.50em]{below,left}{feat}{sound feature $k$}
\annotate[yshift=-0.55em]{below,right}{inter}{extra gap}
\vspace{8pt}

\noindent where $p_{iws}$ is the miss probability, $G_i$ equals 1 for the target group, $F_{wk}$ indicates phonological feature $k$, and $\gamma_s$ is the system effect; the reported interaction odds ratio is $\exp(\beta_{3k})$. Feature sets are ``th'' (\textit{these, things, with, thick, three, brother, the}), final clusters (\textit{things, spoons, slabs, bags, kids, six, ask}), non-``s'' initial clusters (\textit{please, bring, three, frog, train, blue, brother, plastic, fresh, from}), final voiced obstruents (\textit{bob, frog, big, red, need, peas, cheese, these, please, five, of}), initial ``s'' plus a consonant (\textit{stella, store, spoons, snow, snack, small, snake, scoop, station, slabs}), high vowels (\textit{peas, meet, please, three, these, cheese, need, we, six, things, bring, with, thick, big, kids, will, into}), and the function-word indicator. Five system--word pairs with $\geq 50\%$ native miss rate are excluded (Meta: \textit{maybe, peas, snow}; Vosk: \textit{red, thick}), and $p$-values are Holm-corrected across the six sound categories.

\paragraph{Full Odds Ratios} Table~\ref{tab:odds} summarizes the interaction odds ratios from Figure~\ref{fig:odds} across all four engines alongside a sensitivity check omitting Vosk. Restricted consonant contrasts remain elevated when Vosk is excluded, confirming that phonological transfer is not driven solely by the weakest offline recognizer, whereas shared high vowels add no extra risk in either setting.

\begin{table}[H]
\centering
\small
\setlength{\tabcolsep}{3.2pt}\setlength{\aboverulesep}{0pt}\setlength{\belowrulesep}{0pt}\setlength{\extrarowheight}{1.15pt}
\begin{tabular}{lrrrr}
\toprule
 & \multicolumn{2}{c}{\textbf{All 4 systems}} & \multicolumn{2}{c}{\textbf{No Vosk}} \\
\textbf{Category} & Non-nat. & T\&K & Non-nat. & T\&K \\
\midrule
``th'' sounds & \textbf{2.05} & \textbf{2.61} & 2.64 & \textbf{3.07} \\
Final clusters & \textbf{1.58} & \textbf{2.00} & \textbf{3.84} & 1.84 \\
Initial clusters & \textbf{1.57} & \textbf{1.68} & 1.94 & 1.53 \\
Final voiced & \textbf{1.34} & \textbf{2.04} & \textbf{3.66} & \textbf{2.19} \\
\midrule
Initial ``s''+C & 1.20 & \textbf{1.33} & 1.44 & 0.97 \\
High vowels & 0.78 & 0.86 & 0.63 & 0.77 \\
\bottomrule
\end{tabular}
\caption{Interaction odds ratios for non-native versus native speakers (Non-nat.) and Thai and Khmer versus other non-native speakers (T\&K). Bold values are significant after Holm correction ($p < .05$).}
\label{tab:odds}
\end{table}

\paragraph{Speaker-Background GEE and Cross-System Overlap} Figure~\ref{fig:background}b fits a Gaussian GEE across all 236 non-native speakers and four systems with exchangeable speaker correlation and country and system fixed effects. Starting age, speaker age, and English-speaking residence are statistically significant ($p < .001$, $.004$, and $.017$), whereas gender and learning style are not ($p = .073$ and $.85$); unadjusted gender differences also remain non-significant after correction (all $p \geq .052$). Within countries, later onset consistently lowers accuracy, and country gaps persist among learners who began English by age 10 (all $p \leq .011$, excluding Cambodia with $n = 2$). Speaker ranks align closely across engines ($\rho = .66$--.77), with Thai and Bangladeshi speakers accounting for over half of the 37 speakers in the bottom quartile on all four systems.

\subsection{Model Scale and Wispr Post-Processing}
\label{app:scale}

Figure~\ref{fig:scale_post} compares Meta's 300M and 1B checkpoints across all 326 recordings alongside Wispr Flow's list-reformatting rates. Scaling Meta improves non-native accuracy more than native accuracy ($p < .0001$) and cuts the typical native gap by two-thirds, yet country rank order barely moves ($\rho = .93$) and three Nepali recordings drop sharply on the larger model.

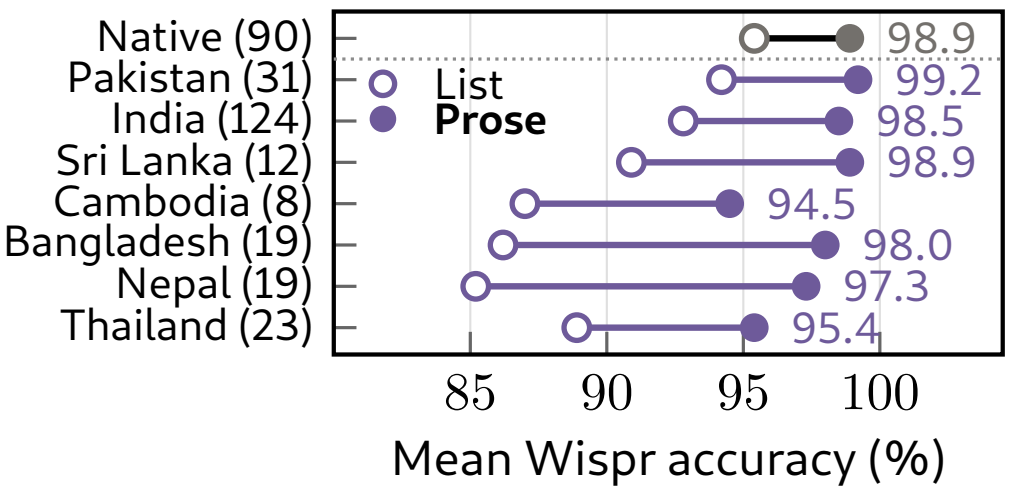
\begin{figure}[H]
\centering
\begin{tikzpicture}[font=\figfont]
\begin{axis}[
  width=0.78\columnwidth, height=3.85cm, y dir=reverse,
  xmin=80, xmax=104.5, xtick={85,90,95,100},
  ytick={0,1,2,3,4,5,6,7}, yticklabels={Native (90),Pakistan (31),India (124),Sri Lanka (12),Cambodia (8),Bangladesh (19),Nepal (19),Thailand (23)},
  ymin=-0.65, ymax=7.65, xmajorgrids, grid style={gray!25}, tick label style={font=\figtick},
  xlabel style={font=\figlabel, yshift=2pt}, xlabel={Mean Wispr accuracy (\%)}]
\draw[densely dotted, black!45, line width=0.6pt] (axis cs:80,0.5) -- (axis cs:104.5,0.5);
\draw[baseline, line width=1.2pt] (axis cs:95.4,0) -- (axis cs:98.9,0);
\draw[closedline, line width=1.2pt] (axis cs:94.2,1) -- (axis cs:99.2,1);
\draw[closedline, line width=1.2pt] (axis cs:92.8,2) -- (axis cs:98.5,2);
\draw[closedline, line width=1.2pt] (axis cs:90.9,3) -- (axis cs:98.9,3);
\draw[closedline, line width=1.2pt] (axis cs:87.0,4) -- (axis cs:94.5,4);
\draw[closedline, line width=1.2pt] (axis cs:86.2,5) -- (axis cs:98.0,5);
\draw[closedline, line width=1.2pt] (axis cs:85.2,6) -- (axis cs:97.3,6);
\draw[closedline, line width=1.2pt] (axis cs:88.9,7) -- (axis cs:95.4,7);
\addplot[only marks, mark=*, mark size=2.4pt, mark options={draw=baseline, fill=white, line width=1pt}] coordinates {(95.4,0)};
\addplot[only marks, mark=*, mark size=2.4pt, mark options={draw=closedline, fill=white, line width=1pt}] coordinates {(94.2,1) (92.8,2) (90.9,3) (87.0,4) (86.2,5) (85.2,6) (88.9,7)};
\addplot[only marks, mark=*, mark size=2.5pt, mark options={draw=baseline, fill=baseline}] coordinates {(98.9,0)};
\addplot[only marks, mark=*, mark size=2.5pt, mark options={draw=closedline, fill=closedline}] coordinates {(99.2,1) (98.5,2) (98.9,3) (94.5,4) (98.0,5) (97.3,6) (95.4,7)};
\node[font=\figtick, text=baseline, anchor=west] at (axis cs:99.5,0) {98.9};
\node[font=\figtick, text=closedline, anchor=west] at (axis cs:99.8,1) {99.2};
\node[font=\figtick, text=closedline, anchor=west] at (axis cs:99.1,2) {98.5};
\node[font=\figtick, text=closedline, anchor=west] at (axis cs:99.5,3) {98.9};
\node[font=\figtick, text=closedline, anchor=west] at (axis cs:95.1,4) {94.5};
\node[font=\figtick, text=closedline, anchor=west] at (axis cs:98.6,5) {98.0};
\node[font=\figtick, text=closedline, anchor=west] at (axis cs:97.9,6) {97.3};
\node[font=\figtick, text=closedline, anchor=west] at (axis cs:96.0,7) {95.4};
\draw[closedline, fill=white, line width=1pt] (axis cs:81.8,1.1) circle[radius=2.2pt];
\node[font=\figtick, text=black, anchor=west] at (axis cs:82.9,1.1) {List};
\draw[closedline, fill=closedline] (axis cs:81.8,1.95) circle[radius=2.3pt];
\node[font=\figtick\bfseries, text=black, anchor=west] at (axis cs:82.9,1.95) {Prose};
\end{axis}
\end{tikzpicture}
\caption{Wispr Flow mean word accuracy on list-formatted (open circles) versus prose transcripts (filled circles) by country. \textbf{Takeaway:} Bullet-list reformatting lowers accuracy by 5 to 12 points in every country.}
\label{fig:wispr_prose}
\end{figure}

Figure~\ref{fig:wispr_prose} isolates Wispr Flow's automatic reformatting by comparing list-formatted and plain-prose transcripts within each country. Bullet-list reformatting lowers accuracy across every cohort; restricting evaluation to unformatted prose cuts Wispr's native--non-native gap by more than half, though country differences remain ($p = .005$).

\end{document}